\documentclass[11pt]{article}
\PassOptionsToPackage{hyperfootnotes=false}{hyperref}
\usepackage[preprint]{acl}
\usepackage{latexsym}
\usepackage[utf8]{inputenc}
\usepackage[T1]{fontenc}
\usepackage{inconsolata}
\usepackage{xspace}

\usepackage{graphicx}
\usepackage{xcolor}
\definecolor{deepslate}{HTML}{1E3A66}
\definecolor{coolblue}{HTML}{4F8FD6}
\definecolor{softperi}{HTML}{8FA6E3}
\definecolor{warmcream}{HTML}{F2D6A6}
\definecolor{lavblue}{HTML}{C5B5E8}
\definecolor{coralred}{HTML}{E76B6B}
\definecolor{nearwhite}{HTML}{F7F8FB}
\usepackage{colortbl}
\usepackage[most]{tcolorbox}

\usepackage{booktabs}
\usepackage{multirow}
\usepackage{adjustbox}
\usepackage{makecell}
\usepackage{tabularx}
\usepackage{longtable}
\usepackage{array}
\usepackage{subcaption}
\usepackage{wrapfig}

\usepackage[patch=none]{microtype}
\usepackage{times}
\usepackage{caption}
\usepackage{stfloats}
\usepackage{lineno}
\usepackage{textcomp}
\usepackage{balance}
\usepackage{needspace}
\usepackage{placeins}
\usepackage{enumitem}

\usepackage[ruled,linesnumbered]{algorithm2e}
\usepackage{algpseudocode}
\usepackage{listings}
\usepackage{verbatim}

\usepackage{amsmath}
\usepackage{amsfonts}
\usepackage{bm}
\usepackage{amssymb}
\usepackage{amsthm}

\usepackage{pifont}

\SetKwInput{KwInput}{Input}

\SetKwInput{KwOutput}{Output}

\SetKwComment{Block}{$\triangleright$\ }{}

\SetKwComment{Comment}{//  }{}

\DontPrintSemicolon

\SetKwIF{If}{ElseIf}{Else}{if}{}{else if}{else}{end if}%

\def\HiLi{\leavevmode\rlap{\hbox to \hsize{\color{gray!20}\leaders\hrule height .8\baselineskip depth .5ex\hfill}}}

\definecolor{darkblue}{rgb}{0, 0, 0.5}
\definecolor{bestcell}{HTML}{D4EDDA}
\definecolor{worstcell}{HTML}{F8D7DA}
\definecolor{baselinerow}{HTML}{EAEAEA}

\hypersetup{
  colorlinks=true,   
  citecolor=darkblue, 
  linkcolor=darkblue, 
  urlcolor=darkblue   
}

\theoremstyle{plain}

\theoremstyle{definition}

\theoremstyle{remark}

\def\eqref#1{equation~\ref{#1}}

\def\1{\bm{1}}

\DeclareMathAlphabet{\mathsfit}{\encodingdefault}{\sfdefault}{m}{sl}
\SetMathAlphabet{\mathsfit}{bold}{\encodingdefault}{\sfdefault}{bx}{n}

\DeclareMathOperator{\sign}{sign}

\hypersetup{
  pdftitle={Real Returns, Misleading Lessons: Experience Mirage in Financial LLM Agents},
  pdfauthor={Yuxuan Zhao and Sijia Chen}
}
\title{Real Returns, Misleading Lessons: Experience Mirage\\ in Financial LLM Agents}

\author{Yuxuan Zhao \quad Sijia Chen\thanks{Corresponding author.}\\
  The Hong Kong University of Science and Technology (Guangzhou)\\
  \texttt{sijiachen@hkust-gz.edu.cn}\\
  Project page: \href{https://agenticfinlab.github.io/Experience-Mirage/}{\textcolor[HTML]{DA3D8F}{https://agenticfinlab.github.io/Experience-Mirage/}}}

\begin{document}
\maketitle

\begin{abstract}
We identify \emph{experience mirage} in financial large language model (LLM) agents: even real trading experiences can provide unreliable or harmful guidance. Combining statistical analyses with controlled interventions, our multi-year evaluations across six memory methods, three LLMs, and three market datasets show that this problem arises during both \emph{memory formation} and \emph{memory reuse}. During memory formation, trading returns reflect both market movements and trading actions. Agents may remember a profitable rebalance as a success even when it earned less than leaving holdings unchanged. During memory reuse, a lesson from a trade that outperformed its reference can lower the next decision's net return, even when the agent sees current market conditions and past reuse outcomes. Controlled experiments show that models can accurately select useful experiences when the rules for applying them are clear or can be learned from sufficient examples. In real markets, however, models still struggle to identify which experiences benefit current decisions, even when they state the conditions for reuse and check whether the current context matches. Stronger reasoning also does not consistently improve returns: it sometimes avoids harmful choices but can reduce returns by missing more profitable opportunities. Reliable financial memory requires correctly evaluating past actions and judging whether their lessons apply to current decisions.
Our source code is available at \href{https://github.com/AgenticFinLab/Experience-Mirage}{this https URL}.
\end{abstract}

\addtocontents{toc}{\protect\setcounter{tocdepth}{-1}}

\section{Introduction}
\label{sec:introduction}

Memory enables large language model (LLM) agents to retain past experiences and use them to guide subsequent decisions \citep{reflexion-neurips23,expel-aaai24,voyager-tmlr24,awm-icml25,mem0-ecai25,memoryos-emnlp25}. Recent work uses task feedback to learn how memories should be formed, maintained, and retrieved \citep{agemem-acl26,memrl2026,memoryr2-2026}. In tasks with clear success criteria, such as code generation, tests provide direct feedback on past attempts \citep{reflexion-neurips23}. Across tasks, recurring patterns can be distilled into reusable lessons and skills \citep{expel-aaai24,voyager-tmlr24,awm-icml25}. These advances have made memory a widely used approach to improving agent performance.

\begin{figure}[t]
    \centering
    \includegraphics[width=\columnwidth]{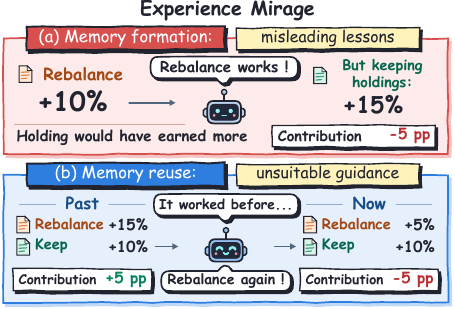}
    \caption{\emph{Experience mirage}: genuine trading experiences can provide unreliable or harmful guidance for financial agents. (a) \emph{Memory formation}: trading outcomes can mislead the evaluation of past actions. (b) \emph{Memory reuse}: a trade that beat its reference may yield unsuitable guidance for a new decision.}
    \label{fig:memory-gaps}
\end{figure}

Financial agents also use memory to learn from past trades and guide future investments \citep{finmem-aaaiss24,finagent-kdd24,Fincon-neurips24}. Unlike tasks with clear success criteria, trading returns reflect market movements and existing holdings as well as the agent's actions. A profitable rebalance may therefore underperform leaving holdings unchanged, yet still be remembered as successful. Portfolio performance attribution uses a benchmark portfolio to assess what active investment decisions contributed to returns \citep{brinson1986determinants}. We use this comparison to study what an agent learns from a trade: how does its lesson change when feedback reports what the trade earned over a reference strategy? Prior work highlights noisy feedback and changing markets \citep{finevolvebench2026}, while recent memory research studies how to assign rewards to memory operations \citep{memoryr2-2026,himpo-2026,cmi-2026}. However, identifying which memories contributed to an outcome does not establish whether the original trade outperformed its reference or whether the resulting experiences will benefit future decisions.

We identify an \emph{experience mirage} in financial LLM agents: real trading experiences can provide misleading or harmful guidance. We examine this problem across two stages, as shown in Figure~\ref{fig:memory-gaps}. During \emph{memory formation}, trading outcomes can misrepresent past actions' contributions, leading agents to learn misleading lessons. During \emph{memory reuse}, even lessons from trades that outperformed their reference may not apply to current decisions.

We evaluate six memory methods and three LLMs across three market datasets using multi-year statistical analyses and controlled interventions. Audits of deterministic portfolio strategies show that portfolio returns and action contributions relative to unchanged holdings have opposite signs in 52.2--59.2\% of records where both magnitudes reach at least 50 basis points. In separate rolling evaluations, replacing return feedback with contribution-based feedback relative to a neutral allocation improves subsequent returns in only 18 of 36 comparisons. Decision traces show that agents turn evaluations of individual trades into broader strategy recommendations and follow them in new market states, sometimes reducing returns. Changing historical feedback can change the lessons agents follow without ensuring better decisions.

We test whether agents can select useful experiences at decision time. Even with contribution-based evaluations, current market context, and past reuse outcomes, LLM-based selection outperforms no memory in only five of nine settings, while beneficial choices exist in all nine. Controlled experiments show that thinking-enabled models select useful experiences when reuse rules are clear or can be learned from sufficient examples. In real markets, however, agents make harmful choices even after stating reuse conditions and checking whether the current context matches. Stronger reasoning does not consistently improve returns: it can avoid harmful choices but also lower returns by missing profitable opportunities.

\textbf{Contributions.} In this paper, we characterize \emph{experience mirage} across memory formation and reuse, trace how historical evaluations shape future decisions, and reveal the gap between following reuse rules and identifying useful experiences in real markets. Our findings highlight the need to evaluate both past action contributions and the value of experiences at reuse.
\section{Evaluating Financial Memory}
\label{sec:memory-value}

Let $s$ and $t$ denote historical and current decision times, with $R_s(a)$ and $R_t(a)$ denoting the return after costs from action $a$ over the respective holding periods. Within each action comparison, we fix initial holdings, the realized market path, and the execution and cost model.

\paragraph{Portfolio outcome.}
The realized return of the historical action $a_s$ is $Y_s = R_s(a_s)$.
It records how much the portfolio gained or lost.

\paragraph{Historical action contribution.}
A prespecified reference strategy determines the alternative action $a_s^{\mathrm{ref}}$ at the historical decision time. We evaluate both actions from the same initial holdings and define the historical action contribution as $C_s = J_s(a_s) - J_s(a_s^{\mathrm{ref}})$, where $J_s$ is the score used to evaluate both actions. Positive and negative contributions indicate that the historical action outperforms or underperforms the reference, respectively.
The historical audit uses $J_s=R_s$ and compares four reference actions: unchanged holdings, constrained equal weight, neutral mean--variance, and inverse volatility. Appendix~\ref{app:scoring-execution} describes how we construct each reference portfolio. The rolling feedback study uses a cost-adjusted, risk-sensitive score and a neutral mean--variance allocation as its reference. When $J_s=R_s$, opposite signs of $Y_s$ and $C_s$ indicate \emph{Outcome Misattribution}.

\paragraph{Current reuse value.}
For an experience $m$ formed from the historical decision at $s$, let $a_t^m$ denote the current action taken using it and $a_t^0$ the reference action without using it. Its reuse value is $U_t(m) = R_t(a_t^m) - R_t(a_t^0)$. A positive value means that using the experience improves the current decision's return after costs.
The reference action may still rebalance the portfolio, and using an experience may involve adapting its historical allocation. \emph{Contextual Reversal} occurs when $C_s>0$ but $U_t(m)<0$: the historical action was beneficial, but reusing its experience is harmful. This comparison measures the value of the current reuse decision; cumulative portfolio returns also reflect the sequence of decisions and resulting holdings.
Agents select memories using current context and past outcomes. We evaluate $U_t(m)$ once the current decision's return is observed.

\section{Experiments}
\label{sec:experiments}

\subsection{Experimental Setup}
\label{sec:experimental-setup}

\begin{figure*}[t]
    \centering
    \includegraphics[width=\textwidth]{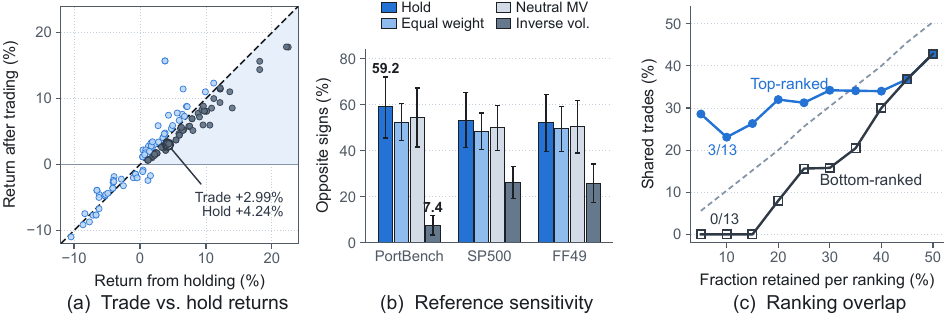}
    \caption{How portfolio returns and action contributions evaluate the same trades. (a) Of 125 eligible \texttt{PortBench} trades, 93 earned positive net returns. The shaded region contains the 58 profitable trades that earned less than holding the original portfolio. (b) Bars show the fraction of trades with opposite return and contribution signs for each reference, with date-clustered 95\% intervals. Eligibility requires both absolute magnitudes to reach 50 basis points under that reference. (c) The same 125 trades are ranked by net return and by contribution relative to holding. Each curve gives the fraction shared by the two highest- or lowest-ranked lists as their size increases from 5\% to 50\% of the sample, rounded up to a whole trade. At 10\%, the two top lists share three of 13 trades and the bottom lists share none. The dashed line gives expected overlap for two independent random rankings.}
    \label{fig:outcome-behavior}
\end{figure*}

We evaluate GLM-5.3-Flash \citep{glm53flash-2026}, Hy3 \citep{hy3-2026}, and Doubao-Seed-2.0-Pro \citep{seed2-2026} on three market datasets: \texttt{PortBench}, a multi-asset dataset \citep{portbench-2026}; \texttt{SP500}, a fixed set of 50 representative S\&P 500 stocks; and \texttt{FF49}, a collection of 49 industry portfolios \citep{french49-data}. The main rolling evaluation spans 2022--2025, with 48 monthly decision points. Experiments use temperature 0 and default output limits of 16,000 tokens per inference stage and 8,192 per selection.

We adapt six memory methods to a shared portfolio framework: FinMem \citep{finmem-aaaiss24} (layered financial memory), Reflexion \citep{reflexion-neurips23} (verbal reflection), Mem0 \citep{mem0-ecai25} (fact extraction and updating), AgeMem \citep{agemem-acl26} (operation-based memory management), MemHarness \citep{memharness2026} (principle reconstruction), and Experience-Following \citep{experience-following-acl26} (reuse-based experience maintenance). They differ in experience storage, updating, retrieval, and presentation to agents.

Each month, agents update memory with settled feedback and generate asset signals from current information and retrieved experiences. A shared optimizer converts these signals into portfolio allocations. Paired conditions use the same market data, portfolio constraints, and execution and cost model. We report cumulative net returns and compare local returns from the same current holdings. Appendix~\ref{app:experimental-details} provides LLM and dataset details, memory implementations, and evaluation settings.

\subsection{Evaluating Past Actions}
\label{sec:outcome-audit}

\paragraph{Finding 1: Real trading outcomes can mislabel past actions.}
We evaluate 1,572 trades from deterministic portfolio strategies against four reference actions on the same realized market path, after costs. Portfolio returns and action contributions have opposite signs under every reference, with the lowest disagreement rates under inverse volatility in all three markets, as shown in Figure~\ref{fig:outcome-behavior}(b).

On \texttt{PortBench}, 58/93 qualifying profitable trades earn less than leaving holdings unchanged, and 16/32 losing trades earn more, as shown in Figure~\ref{fig:outcome-behavior}(a). The reference also changes which agent trades count as successes. Among 870 trades from the memory agents that qualify under both unchanged holdings and inverse volatility, switching to inverse volatility yields just 12 more positive contributions but reverses the sign for 306 trades. Ranking the 125 eligible \texttt{PortBench} trades by return or contribution selects only three of the same 13 trades in the top decile, as shown in Figure~\ref{fig:outcome-behavior}(c). Appendix~\ref{app:historical-audits} gives the market-specific counts and further ranking comparisons.

Experiences with conflicting return and contribution signs enter later decisions. In a separate audit of 32 Hy3 and Doubao portfolio trajectories, 3,569 of 7,020 retrievals (50.8\%) present experiences with opposite return and contribution signs. Each experience counts once per decision.

A complementary comparison measures the overall effect of retrieved memory. Across 1,440 decisions with retrieved memory and valid outputs in both the memory and current-information-only conditions, memory raises local returns in 699, lowers them in 704, and leaves them unchanged in 37. Larger allocation changes accompany larger gains or losses. Appendix~\ref{app:historical-audits} provides further details.

\subsection{From Historical Feedback to Trading Advice}
\label{sec:feedback-correction}

\begin{figure*}[t]
    \centering
    \includegraphics[width=\textwidth]{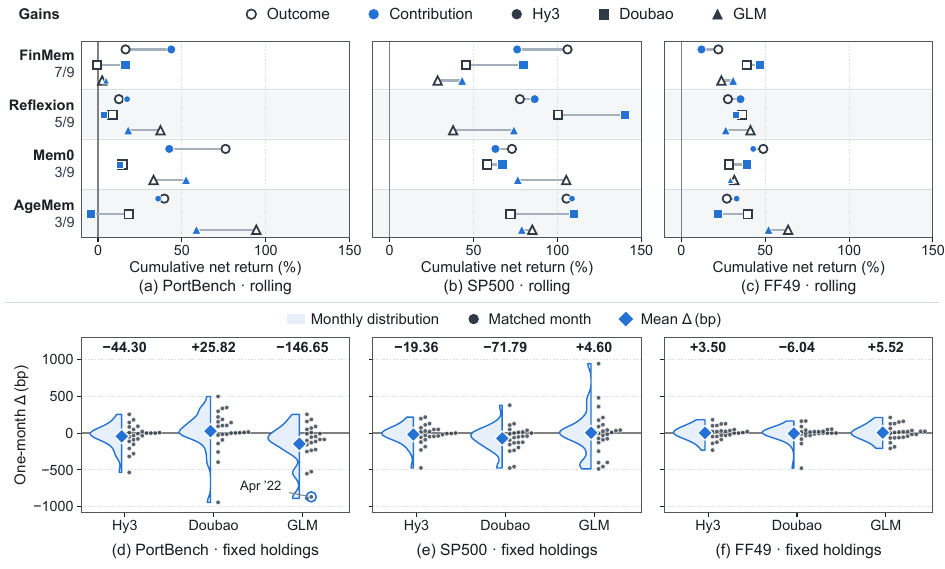}
    \caption{How historical feedback affects net returns. (a)--(c) Each line connects cumulative returns under outcome and contribution feedback over 2022--2025. Counts show how often contribution feedback improves returns across nine settings per method. (d)--(f) With holdings fixed and no risk penalty, each dot gives the one-month return difference between reference-subtracted and absolute feedback, averaged over two draws. Diamonds and labels give the mean over 24 months. Both experiments use a neutral mean--variance reference.}
    \label{fig:feedback-effects}
\end{figure*}

\paragraph{Finding 2: Changing historical feedback changes trading advice without consistently improving decisions.}
To test the effect of changing historical feedback, we replace portfolio-outcome feedback with action contribution and compare subsequent returns. The reference here is a neutral mean--variance allocation. The contribution score compares proposed and reference allocations after costs and penalizes return variability. Under each feedback rule, agents update their own memories and holdings over 2022--2025. The main analysis covers 36 LLM--method--dataset comparisons: nine each for Reflexion, Mem0, FinMem, and AgeMem. The 18 MemHarness and Experience-Following comparisons, whose methods retain additional structured feedback or memory-quality updates, are reported separately in Appendix~\ref{app:feedback-sensitivity}.

As panels (a)--(c) of Figure~\ref{fig:feedback-effects} show, contribution-based feedback raises returns in 18/36 cases, with a mean difference of $+0.85$ percentage points (pp) and a range from $-35.66$ to $+40.01$ pp. FinMem improves in 7/9 settings, Reflexion in 5/9, and Mem0 and AgeMem in 3/9 each. Contribution-based feedback therefore does not consistently improve subsequent returns.

The rolling comparison combines reference subtraction, risk penalties, and diverging portfolio histories. To separate these effects, we cross absolute versus reference-subtracted feedback with $\lambda=0$ and $\lambda=3$ on 24 historical--current state pairs per market, shared by three LLMs. Historical actions, current states and holdings, and optimizer settings remain fixed. We compare one-month net returns over two repeats per condition. Without a risk penalty, reference subtraction yields positive point estimates in four of nine comparisons, as shown in panels (d)--(f) of Figure~\ref{fig:feedback-effects}. It lowers GLM--\texttt{PortBench}'s mean return by 146.65 bp; its 95\% interval lies below zero after adjustment for nine comparisons, while eight others include zero, as shown in Table~\ref{tab:reference-subtraction}. Appendix~\ref{app:factorial-feedback} reports the full factorial comparison.

\begin{figure*}[t]
    \centering
    \includegraphics[width=\textwidth]{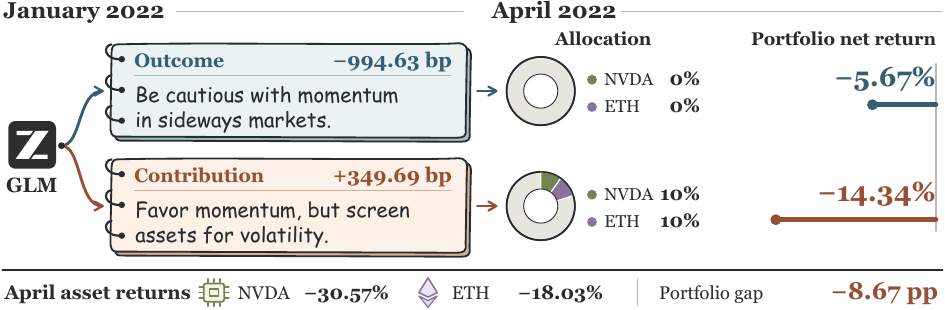}
    \caption{Two lessons GLM drew from the same January trade on \texttt{PortBench}. The notebooks paraphrase GLM's advice after absolute feedback (blue) and feedback relative to the neutral mean--variance allocation (orange). In April, the second portfolio held 10\% each in NVDA and ETH. Both assets fell, and that portfolio lost 8.67 percentage points more. Weights and net returns average two draws from identical starting holdings.}
    \label{fig:experience-mirage-case}
\end{figure*}

A paired GLM momentum case shows how historical evaluation informs the next decision. A January 2022 action receives negative absolute feedback but positive contribution relative to the neutral allocation. With negative feedback, GLM warns about momentum in sideways markets; with positive contribution, it endorses momentum with volatility screening, noting limited evidence. In the same April 2022 state, this advice accompanies greater NVDA and ETH exposure, whose subsequent declines lower mean monthly net return from $-5.67\%$ to $-14.34\%$, as shown in Figure~\ref{fig:experience-mirage-case}. Trading costs are slightly lower in the contribution condition. Historical evaluation changes GLM's strategy recommendation but does not establish that momentum will help the current decision.

The same issue can arise when advice becomes more cautious. In a second paired case, contribution feedback discourages volatile momentum positions before the November 2023 cryptocurrency rally, reducing exposure from 62.5\% to 20.0\% and net return from 16.39\% to 7.51\%. These cases were selected after inspecting results; the complete traces and their scope are given in Appendix~\ref{app:factorial-feedback}. They show how evaluations of individual actions become broader recommendations, without identifying an individual sentence's causal effect.

Longer trajectories show that agents also retain such recommendations as payoffs change. On \texttt{SP500}, Hy3--FinMem's outcome-based reflections repeatedly advise against asset tilts; 45/47 settled decisions supply no active signals and execute the neutral mean--variance allocation. Contribution-based reflections instead cite early positive credit to support tilts toward recent winners; all 47 decisions supply active signals. Mean monthly turnover rises from 0.497 to 1.426. Additional trading costs and unfavorable exposures together lower cumulative return by 30.02 pp.

\begin{figure*}[t]
    \centering
    \includegraphics[width=\textwidth]{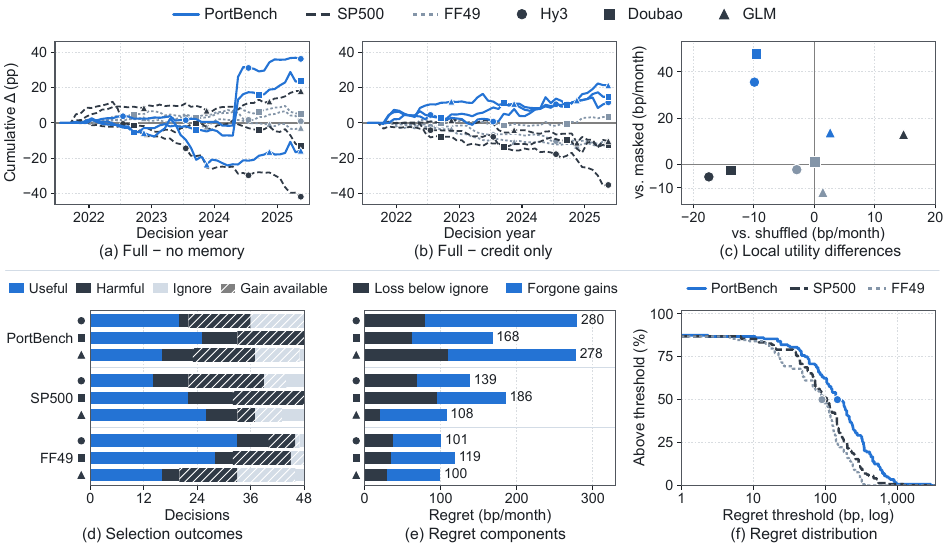}
    \caption{Returns and regret from memory selection. (a)--(b) Cumulative return differences between full information and each control, averaged over two draws along each policy's own holdings path. (c) Local utility differences from common holdings relative to shuffled transfer outcomes and masked state. (d) Each row shows 48 decisions under the original cue display. Hatching marks harmful reuse or ignore when a profitable alternative existed. (e) Losses below ignore and forgone gains sum to mean regret. (f) Each curve gives the share of 144 decisions per market above each regret threshold. Dots mark medians.}
    \label{fig:applicability-value}
\end{figure*}

On \texttt{PortBench}, the same model and memory method show the opposite pattern. Contribution feedback produces no active signals in 28/47 decisions, versus active signals in all 47 outcome-feedback decisions. Hy3 repeatedly reuses a hold rule while the market remains labeled sideways, even as individual asset signals change. Lower cryptocurrency exposure reduces the April 2022 loss from 17.11\% to 7.73\%, but misses the October 2023 rally, returning $-2.57\%$ rather than $+16.25\%$. Thus, retaining the same recommendation can protect against one market move and miss another. These paths have different holdings and histories; Appendix~\ref{app:feedback-rules} traces the recorded advice and allocations. A separate 2018--2021 retrieval comparison in Appendix~\ref{app:temporal-extension} also shows how past evaluations shape the use of retrieved experiences.

\subsection{Judging Whether an Experience Applies}
\label{sec:current-applicability}

\paragraph{Finding 3: Agents struggle to identify which experiences benefit current decisions.}
The momentum case raises a decision-time question: can agents identify useful experiences given historical contribution, current market context, and past reuse outcomes? We test this judgment through a fixed selection interface, then examine selection under known rules and the effects of stronger reasoning on market choices.

We construct candidate experiences from Reflexion, Mem0, FinMem, and AgeMem under contribution-based feedback. At each eligible month, the agent receives up to six mature candidates, current state and holdings, and up to twelve settled examples of past memory reuse, termed historical transfer examples. It chooses a candidate to \emph{apply} or \emph{invert}, or selects \emph{ignore}. Apply blends the current no-memory allocation equally with the historical allocation favored by source contribution (executed or neutral); invert uses the other historical allocation in the same blend. Ignore uses the current no-memory allocation. This interface supplies the contribution-aligned direction and tests which experience to use, rather than the generation of free-text trading advice. Local value compares actions after costs from the same current holdings; Appendix~\ref{app:applicability} provides details.

The evaluation spans nine LLM--dataset settings with two draws each and 42--44 settled months per path. A hindsight comparator chooses the best available action using subsequent returns and outperforms no memory in all nine settings. With full information, agents outperform no memory in only 5/9 settings (55.6\%) and the credit-only rule in 4/9, as shown in panels (a) and (b) of Figure~\ref{fig:applicability-value}. No LLM outperforms no memory on all three datasets. Beneficial choices exist, but their value is observed only afterward.

To assess whether current context and past reuse outcomes improve selection, we compare full information with shuffled utilities for historical transfer examples and with masked current state, holdings, state distance, and turnover. Both controls preserve feasible actions; all selections are evaluated from the full-information policy's current holdings. As panel (c) of Figure~\ref{fig:applicability-value} shows, only 3/9 settings have positive mean effects against both controls, and all 18 local confidence intervals include zero. On \texttt{PortBench}, Hy3 and Doubao improve cumulative returns over no memory by $36.26$ and $23.64$ pp, yet full information changes mean local utility relative to shuffled transfer outcomes by $-9.91$ and $-9.57$ bp per month. The cumulative gains reflect earlier choices and resulting holdings; the local controls do not establish a consistent benefit from the additional information.

\paragraph{Where does selection lose value?}
We examine 432 decisions under the unaltered cue display, with 48 decisions per LLM--market setting. For each decision, we score the chosen action, ignoring memory, and every feasible alternative from identical holdings after costs. The shortfall from the best realized choice has two parts: the loss from doing worse than ignoring memory, and the gain still available above the better of the chosen action and ignore. The second part can arise even when reuse earns a positive return relative to ignore.

Panel (d) of Figure~\ref{fig:applicability-value} shows why the frequency of reuse alone is a poor guide to either loss. Doubao reused memory on all 48 decisions in both \texttt{PortBench} and \texttt{SP500}. Of its 23 and 26 harmful choices, respectively, 15 and 16 had a profitable alternative. Hy3, by contrast, ignored memory in 12 of its 48 \texttt{PortBench} decisions, each time passing over a profitable choice.

The size of these losses also differs across settings, as shown in panels (e) and (f) of Figure~\ref{fig:applicability-value}. On \texttt{SP500}, GLM made 26 useful choices and gained 46.58 bp per month on average relative to ignore. Its losses below ignore averaged 20.90 bp per month, while forgone gains averaged 86.97 bp, or 80.6\% of its total shortfall. Replacing every harmful choice with ignore would recover the first amount while leaving the second. Doubao on the same market incurred comparable losses from both sources (95.75 and 89.82 bp per month). The best alternative is identified in hindsight. Appendix~\ref{app:selection-outcomes} gives the full counts and decomposition.

\subsubsection{Selecting Experiences under Fixed Rules}
\label{sec:learnable-applicability}

We test whether agents can learn and apply a fixed relationship between past examples and current payoffs when examples fully specify it. We generate 24 evaluation families following fixed rules, with examples covering every state--action combination and six candidate experiences. Each family has apply, invert, and ignore targets, with two draws per target. A lookup learner using the same full information selects optimally in all 144 decisions. We compare full information, shuffled responses, masked state, and an explicit rule for Hy3 and Doubao with thinking disabled or enabled, and GLM with thinking enabled. Appendix~\ref{app:learnable-applicability} details the task and information controls.

\begin{table}[t]
\centering\small
\setlength{\tabcolsep}{3pt}
\begin{tabular*}{\columnwidth}{@{\extracolsep{\fill}}llrrrr@{}}
\toprule
LLM & Thinking & Full & Shuffled & \shortstack[r]{State\\masked} & \shortstack[r]{Explicit\\rule} \\
\midrule
Hy3 & Off & 9.7 & 6.9 & 5.6 & 14.6 \\
Hy3 & On & 97.9 & 61.1 & 54.2 & 100.0 \\
Doubao & Off & 13.9 & 9.0 & 6.3 & 16.7 \\
Doubao & On & 86.1 & 56.3 & 40.3 & 99.3 \\
GLM & On & 95.8 & 59.7 & 33.3 & 100.0 \\
\bottomrule
\end{tabular*}
\caption{Exact candidate-and-action accuracy (\%) on generated applicability tasks, with 144 choices per setting and condition. Thinking improves full-information accuracy for both Hy3 and Doubao.}
\label{tab:learnable-applicability}
\end{table}

Enabling thinking in matched Hy3 and Doubao settings raises full-information accuracy from 34/288 (11.8\%) to 265/288 (92.0\%), as shown in Table~\ref{tab:learnable-applicability}. The gains cover both choosing beneficial actions and rejecting actions whose costs exceed their payoff. Across the three thinking-enabled settings, shuffling historical responses reduces mean utility from 1.652--1.716 to between $-0.038$ and $0.015$, showing reliance on the example relationship. Agents can select accurately when that relationship is fixed and sufficiently demonstrated, or the rule is explicit. In the momentum example, whether a historically supported lesson remains useful in the current market state is unresolved.

\subsubsection{Does Stronger Reasoning Improve Memory Reuse?}
\label{sec:evidence-presentation}

\paragraph{Finding 4: Stronger reasoning can help agents avoid harmful reuse but also lead them to forgo profitable actions.}

We compare Hy3 and Doubao's thinking modes under original evidence with fixed holdings and candidates. For 24 fixed target months per LLM and market, we cross original/reversed transfer utilities with two displays differing only in candidate identifiers and order. Each condition has two identical-prompt repeats across the generated task's five LLM settings. Local utility uses subsequent returns; Appendix~\ref{app:crossed-presentation} reports the details.

Stronger reasoning does not consistently improve market returns. Holding original evidence fixed and changing only thinking, Hy3 gains 60.08 bp per month on \texttt{SP500} but loses 40.00 bp on \texttt{FF49}; both directions remain after multiplicity adjustment. Doubao's thinking effects are smaller and uncertain in all three markets.

\begin{figure*}[t]
    \centering
    \includegraphics[width=\textwidth]{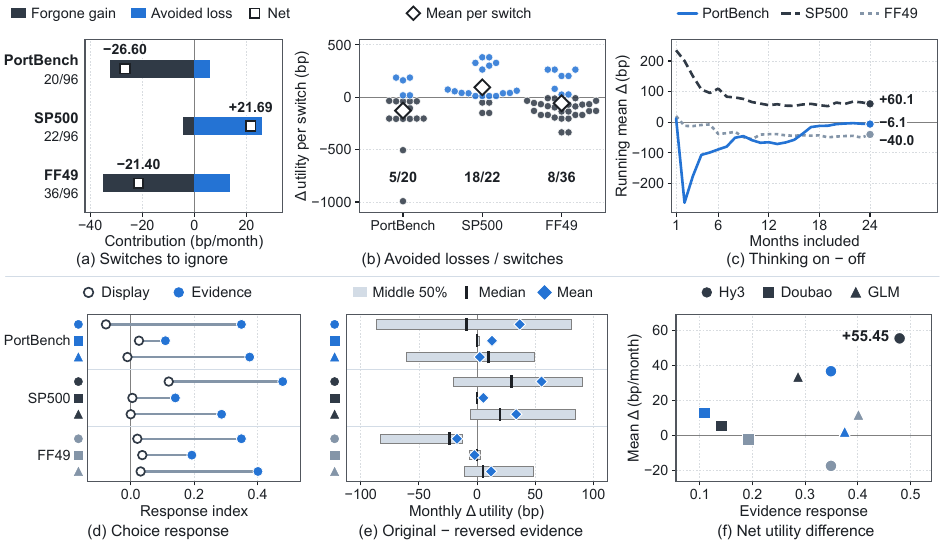}
    \caption{Effects of thinking and transfer evidence. (a)--(c) We compare Hy3 with thinking on and off under original evidence. (a) Bars show losses avoided and gains forgone by switching to ignore, averaged over all 96 pairs per market. Squares mark the net contribution. (b) Each dot shows one switch. Counts give losses avoided out of all switches. (c) Running mean utility change across all choices. (d) With thinking enabled, response indices adjust for identical-prompt disagreement. (e) Original minus sign-reversed evidence, averaged over two displays and two repeats per month. Bars span the middle half of 24 monthly differences. (f) Evidence response and mean utility difference for each model and market.}
    \label{fig:thinking-choice-value}
\end{figure*}

Panels (a)--(c) of Figure~\ref{fig:thinking-choice-value} show how choice transitions contribute to this contrast. On \texttt{SP500}, 18/22 Hy3 switches to ignore avoid losses, whereas 28/36 switches on \texttt{FF49} discard beneficial actions. Ignore switches contribute $+21.69$ bp to the \texttt{SP500} gain and $-21.40$ bp to the \texttt{FF49} loss; changes between active choices account for further differences. More cautious reuse therefore has a cost when the rejected actions would have been profitable.

Two recorded judgments show similar caution producing opposite outcomes. In July 2025 on \texttt{SP500}, Hy3 cites losses in historical transfers with similar state distance and turnover, switches to ignore, and avoids a 381.11 bp loss. In September 2023 on \texttt{FF49}, it rejects reuse because current state distances exceed those of positive historical transfers, forgoing a 335.38 bp gain. Across \texttt{FF49}, increased forgone gains explain 98.1\% of utility decline. These judgments show that checking current context can accompany useful caution or missed opportunities. Appendix~\ref{app:thinking-market-value} details all transitions, regret decompositions, and counterexamples.

Doubao's choices illustrate the gap between rule execution and judging market applicability. With thinking enabled and original evidence, it selects highest-contribution candidates in 250/288 decisions, versus 265/288 with thinking disabled. Yet 125/288 choices yield negative current utility in both settings. Choices remain concentrated on past success despite available current state and transfer outcomes, although it follows an explicit rule almost perfectly in the generated task. Source contribution is not independently varied, so this association is descriptive.

With thinking enabled, evidence response exceeds presentation response in all three LLMs across all markets, as panel (d) of Figure~\ref{fig:thinking-choice-value} shows. Panels (e) and (f) show that original transfer evidence raises Hy3's mean local utility by 55.45 bp on \texttt{SP500} relative to reversed evidence. Effects elsewhere remain uncertain. Appendix~\ref{app:crossed-presentation} details the response decomposition and utility comparisons.

The paired momentum case and these selection tests expose the two judgments behind experience mirage. Historical feedback supports an assessment of a past action under its reference and realized market path. Useful guidance also requires judging whether the proposed action benefits the current decision, even when the agent can state a reuse rule and compare contexts.

\section{Related Work}
\label{sec:related-work}

Early agent memory systems turned past interactions into reusable guidance through reflection and experience abstraction \citep{reflexion-neurips23,expel-aaai24,voyager-tmlr24}. More recent methods use task feedback to learn which experiences to retain and retrieve \citep{agemem-acl26,memrl2026,mcma-acl26}. This reliance on feedback makes attribution important: local comparisons distinguish memory operations from overall task success \citep{memoryr2-2026,himpo-2026}, while entry interventions and reconstruction examine how experience value depends on its use and context \citep{cmi-2026,rocchi2026credit,memharness2026}. Financial agents learn from portfolio outcomes \citep{finmem-aaaiss24,finagent-kdd24,Fincon-neurips24}, but returns mix an action's contribution with market movements and existing holdings. A trade that beat its reference can yield a lesson that becomes unsuitable as holdings and market conditions change. Evaluations under delayed financial feedback also find that experience updates help unevenly across LLMs and prediction horizons \citep{finevolvebench2026}. Financial memory therefore requires evaluating both the historical action and the decision made when its experience is reused. We examine when portfolio returns and action contributions give different assessments of a trade and whether agents can select experiences that improve current decisions before observing new returns. Full related work is provided in Appendix~\ref{app:related-work}.

\section{Conclusion}
\label{sec:conclusion}

We characterize \emph{experience mirage} in financial LLM agents: real trading experiences can provide misleading or harmful guidance during both memory formation and reuse. Trading returns can misrepresent past action contributions, and evaluating a trade relative to a reference can change the strategies agents follow without consistently improving subsequent decisions. In the traced cases, judgments about individual trades become broader recommendations that agents carry into new market states, sometimes reducing returns. Thinking-enabled models can select useful experiences when reuse rules are explicit or learnable from sufficient examples, but identifying useful experiences in real markets remains difficult even when agents state reuse conditions and check the current context. Stronger reasoning can avoid harmful choices but also lower returns by missing profitable opportunities. Financial memory should therefore be evaluated by comparing past trades with a specified reference and measuring whether the resulting lessons improve current decisions.
\section*{Limitations}

We compare six memory methods within a shared portfolio framework, holding portfolio constraints, optimization, and execution settings constant. This design makes differences in memory use easier to interpret, but the adaptations do not capture every capability of the original systems. Our findings therefore concern the evaluated memory mechanisms and interfaces; their behavior within other agent architectures remains to be tested.

Our selection experiments use predefined reuse actions, making it possible to evaluate both harmful adoption and forgone gains over the same available choices. This setting does not cover agents that synthesize new strategies or combine multiple experiences into a new action. Such systems may change both the opportunities offered by memory and the difficulty of identifying useful reuse.

Historical replay allows alternative memory conditions to be evaluated against the same realized market paths. However, our studies revisit historical windows rather than test prospective deployment. Fixed asset panels retain selection and survivorship risks, and historical market information may have appeared in model pretraining. Prospective evaluation is needed to assess whether the observed patterns persist under new market and execution conditions.

\section*{Ethics Statement}
We use publicly available historical market data and synthetic tasks, without private records from individual investors or financial institutions. All portfolio experiments use historical replay.

\section*{LLM Statement}
We used LLM-based tools to polish the writing and refine the language of this paper.

\bibliography{reference}

\clearpage
\appendix
\onecolumn
\addtocontents{toc}{\protect\setcounter{tocdepth}{2}}
\renewcommand{\contentsname}{Appendix Contents}
\tableofcontents
\twocolumn

\section{Extended Related Work}
\label{app:related-work}

\subsection{Learning from Agent Experience}

Agent memory research examines how past interactions can be retained and transformed into guidance for subsequent decisions. Reflection and experience abstraction extract reusable lessons \citep{reflexion-neurips23,expel-aaai24}, and skill and workflow libraries preserve procedures for later tasks \citep{voyager-tmlr24,awm-icml25}. Reusing this experience over time involves maintaining interaction histories \citep{generative-agents-uist23,memorybank-aaai24} and revising records as experience accumulates \citep{amem-neurips25,mem0-ecai25,memoryos-emnlp25}. Systems support access to earlier information through context management and cached representations \citep{memgpt2023,longmem-neurips23}, and preserve reasoning by storing and revising thoughts \citep{think-in-memory2023}. Feedback-driven methods learn how to manage these memories, estimate retrieval utility, and form transferable abstractions \citep{agemem-acl26,memrl2026,mcma-acl26}. Benchmarks examine both access to historical evidence \citep{locomo-acl24,longmemeval-iclr25} and performance when agents learn from feedback or interact with environments \citep{memorybench-icml26,agentbench-iclr24,agentboard-neurips24}. These evaluations address two parts of learning from experience: what an agent remembers and how it uses that information to improve its decisions.

\subsection{Evaluating Actions and Memories}

Portfolio performance attribution asks how much active investment decisions contributed to a portfolio's return. \citet{brinson1986determinants} compare actual returns with those of a policy portfolio to assess the contributions of asset allocation and security selection. \citet{grinblatt1993performance} use the portfolio's own holdings history, relating changes in portfolio weights to subsequent asset returns. The choice of comparison determines the question being answered: a policy portfolio measures performance relative to the investment policy, while past holdings provide a reference for evaluating changes in positions.

Once an agent turns a past action into a lesson, a second question arises: what does that lesson contribute to a later decision? Research on credit assignment traces delayed outcomes to earlier actions \citep{hca-neurips19,rudder-neurips19,cocoa-neurips23}. In agents with memory, those actions can include writing or updating an entry. Memory-R2 and HiMPO compare memory operations from the same memory state \citep{memoryr2-2026,himpo-2026}, while RoMeRL combines feedback on memory states with outcome-level rewards \citep{romerl2026}. Other work examines retrieval: CMI evaluates interventions on retrieved entries against known answers, and CAMEO studies how an entry's effect varies with the surrounding memory bank and the agent using it \citep{cmi-2026,rocchi2026credit}. In trading, for example, a rebalance that underperformed its reference may still yield a useful warning. Its value as a memory depends on what happens when the agent uses that warning in a later decision.

\subsection{Reusing Experience in Finance}

Financial agents reuse experience under changing market conditions and observe the outcomes needed to evaluate that reuse only after acting. Financial systems combine data, tools, and coordinated decision roles \citep{fingpt2023,finrobot2024,tradingagents2024}, with memory-based agents drawing on trading histories to inform subsequent decisions \citep{finmem-aaaiss24,finagent-kdd24,Fincon-neurips24}. Evaluations of complete systems capture the combined performance of these components. FinEvolveBench focuses on experience updates under delayed, noisy feedback and finds benefits that vary by LLM and prediction horizon \citep{finevolvebench2026}. The conditions of reuse are also a focus of memory research. MemHarness adapts retrieved experience to the current state through critique and reconstruction \citep{memharness2026}. Causal confusion and transportability research explain why predictive relationships or effects observed in one setting may fail under changed decision processes or environments \citep{causalconfusion-neurips19,transportability2014}. Backtest selection and information leakage can affect estimates of reuse benefits \citep{pbo2017,leakage2023}. Evidence used to select an experience must be available at decision time. Historical feedback can guide this selection before new returns are observed; current reuse value is evaluated later against a reference decision under the new market conditions, holdings, and costs.

\section{Experimental Setup}
\label{app:experimental-details}

\subsection{LLM Configurations}
\label{app:llm-configurations}

We use Hy3 \citep{hy3-2026}, Doubao Pro \citep{seed2-2026}, and GLM-5.3-Flash \citep{glm53flash-2026} at temperature zero. Hy3 and Doubao expose an explicit thinking switch, which we disable by default and enable for the thinking comparisons. GLM's thinking mode cannot be disabled in our configuration and remains enabled throughout.

The initial output budget sufficed for Hy3 and Doubao but truncated some GLM responses, so we reran affected GLM cases with larger output limits. Paired Hy3 and Doubao thinking comparisons retain the same output limit. LLMs exhibit varying degrees of instruction-following capability; regarding non-compliant outputs, trading decisions default to hold, memory selections to ignore, and generated-task responses count as incorrect with zero utility.

\subsection{Datasets}
\label{app:datasets}

\texttt{PortBench} supplies the multi-asset benchmark design \citep{portbench-2026}. \texttt{SP500} uses daily OHLCV series for a fixed 50-stock subset of S\&P 500 constituents \citep{sp500-index} from Yahoo Finance via yfinance, without tracking historical membership or reproducing official index returns. \texttt{FF49} uses daily value-weighted industry returns from the French Data Library \citep{french49-data}, converted to cumulative-return indices rather than observed security prices. We replay previously studied market windows using only information available at each decision.

\subsection{Memory Mechanisms}
\label{app:memory-implementations}

The six methods use distinct storage and management operations within a common portfolio interface, as shown in Table~\ref{tab:memory-implementations}. Retrieval uses only mature records. Similarity-based methods use deterministic lexical overlap instead of embeddings. Ties use score, availability time, and memory identifier; retrieved text is capped at 8,192 bytes.

\begin{table*}[!t]
\centering
\small
\renewcommand{\arraystretch}{1.14}
\begin{tabularx}{\textwidth}{lXX}
\toprule
\textbf{Mechanism} & \textbf{Stored experience and maintenance} & \textbf{Retrieval in the portfolio interface} \\
\midrule
Reflexion & Verbal reflection and lesson; append new reflections and drop the oldest beyond three. & Three most recent mature reflections. \\
Mem0 & Extracted facts; LLM-selected add, update, delete, or no-change operations. & Lexical top 20; maintenance considers up to 10 existing candidates. \\
FinMem & Short-, mid-, long-term, and reflection layers with decay, cleanup, and access tracking. & Lexical top five per layer, followed by the common text budget. \\
AgeMem & Context summaries and memory records with retain, update, or confirmed-delete operations. & Lexical top three; the inference-time controller operates without reproducing the original policy-training procedure. \\
MemHarness & Local state--action principles and preconditions; critique and reconstruct before use. & Lexical top one, matching the reconstruction-stage selection count. \\
Experience-Following & Experience text, retrieval keys, and source action; track reuse outcomes and remove low-quality records. & Lexical top one; deletion requires at least two observations and mean recorded loss above 100 bp. \\
\bottomrule
\end{tabularx}
\caption{Implemented memory behavior. All mechanisms feed a shared asset-signal and portfolio-optimization pipeline; the comparison concerns these adaptations.}
\label{tab:memory-implementations}
\end{table*}

FinMem initializes importance at the expectations of its original layer-specific distributions: 61, 62, 75, and 75 for short, mid, long, and reflection layers. It retains layer-specific maintenance but uses lexical retrieval and deterministic initialization, adapting rather than reproducing the original trading system. MemHarness and Experience-Following also retain structured feedback or quality-update channels, so we report them separately.

\paragraph{Memory mechanisms in the paired rolling runs.}
We also embedded three methods' original memory mechanisms in the common portfolio framework. On \texttt{FF49}, Reflexion writes a reflection after a negative settled score and retries the historical decision from its original state up to twice. Across four accounts, 84/188 settled trades triggered reflections and 152 historical retries; 178/192 current decisions read a reflection. On \texttt{SP500}, Mem0 v0.1.93 extracts facts, retrieves them by embedding similarity, and chooses whether to add, update, delete, or retain each fact. It added 546 facts, updated 277 and deleted three; 185/192 decisions retrieved stored facts. On \texttt{PortBench}, FinMem's BrainDB retrieves from its short-, mid-, long-term and reflection layers, with importance, recency, migration and forgetting. Each account used all four layers, and 186/188 settlements returned nonzero feedback to cited entries. Price summaries available at decision time supply FinMem's observations; FinMem and Mem0 use the same \texttt{text-embedding-3-small} model. Table~\ref{tab:memory-implementations-feedback} reports the paired returns.

\subsection{Scoring and Portfolio Execution}
\label{app:scoring-execution}

\paragraph{Reference strategies.}
Each strategy determines an alternative action using only information available at the historical decision time.

\textbf{Unchanged holdings.} Leave the existing positions in place. This reference incurs no rebalancing cost and measures what the executed trade added over holding the portfolio through the same market moves.

\textbf{Constrained equal weight.} Assign each of the $N$ eligible assets a target weight of $1/N$. Choose the feasible portfolio that minimizes the sum of squared deviations from those targets under the market's portfolio constraints.

\textbf{Neutral mean--variance.} Run the same constrained mean--variance optimizer with all asset signals set to zero. It uses historical mean returns and their regularized covariance matrix to trade off expected return against portfolio variance. This gives the allocation the optimizer would choose without an active signal.

\textbf{Inverse volatility.} Estimate each eligible asset's volatility as the sample standard deviation of daily returns over their common history. Set target weights proportional to reciprocal volatility, assigning zero target weight to assets with zero volatility, then apply the same projection as for constrained equal weight.

\paragraph{Historical contribution.}
At settlement we price each alternative from the actual initial holdings over the same dates, applying the same execution and fee rules. Thus $C_s$ compares two net returns on the realized path. In live trading, pricing an unexecuted rebalance also requires assumptions about its fills and market impact. The rolling feedback intervention instead compares the proposed allocation with a neutral mean--variance allocation using the score
\begin{equation}
    J_s(a)=\sum_{d=1}^{D}r_d(a)
    -\frac{\lambda}{2}\sum_{d=1}^{D}(r_d(a)-\bar r(a))^2,
\end{equation}
where $r_d(a)$ is the daily shadow-portfolio return and $\lambda=3$. A one-time rebalance cost is deducted from the first daily return. Credit subtracts the neutral allocation's score from the proposal's; outcome feedback uses the realized portfolio's net asset value change. The intervention changes both reference and scoring criterion. The rolling comparison measures cumulative net portfolio returns. The certainty-equivalent score supplies feedback to the agent.

\paragraph{Portfolio configuration.}
The rolling optimizer uses a 252-day lookback, at least 126 observations, ridge regularization $10^{-4}$, and risk aversion 3. Each decision supplies at most 20 non-neutral asset signals in $[-1,1]$. Commission and slippage rates of 0.0005 and 0.001 apply to turnover. All three LLMs use a 10\% per-asset cap; \texttt{PortBench} also caps combined equity, cryptocurrency, and real estate at 65\% and requires at least 20\% in bonds and cash. \texttt{SP500} and \texttt{FF49} have no cross-class restrictions. Fixed universes retain selection and survivorship limitations despite decision-time data cutoffs. Appendix~\ref{app:historical-audits} describes audit samples and periods.

\section{Historical Action Evaluation and Feedback}
\label{app:historical-feedback}

\subsection{Historical Label Audits}
\label{app:historical-audits}

The deterministic strategies are equal weight, 60/40, naive risk parity, covariance risk parity, minimum variance, historical mean--variance optimization, and Black--Litterman. \texttt{PortBench} uses all seven over 60 months in 2019--2023 (420 policy-month records); \texttt{SP500} and \texttt{FF49} each use six, excluding 60/40, over 96 months in 2018--2025 (576 records each). For each reference, qualifying records have absolute net outcome and absolute contribution of at least 50 bp. We first examine unchanged holdings.

\begin{figure*}[tbp]
\centering
\includegraphics[width=\textwidth]{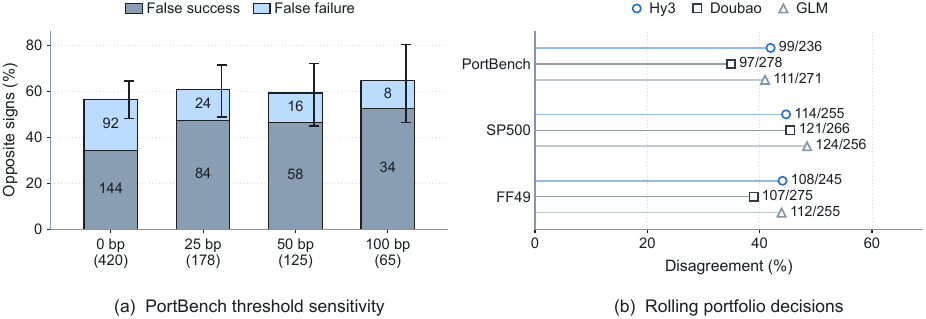}
\caption{Historical disagreement under two definitions of action contribution. (a) Counts of false successes and false failures are stacked as percentages of all eligible \texttt{PortBench} trades at each threshold in basis points. Parentheses give the eligible counts. Whiskers give date-clustered 95\% intervals for total disagreement relative to holding. (b) Each point gives the fraction of eligible rolling decisions with opposite signs. Labels give the underlying counts. The rolling audit uses proposal certainty-equivalent credit against neutral mean--variance allocation and excludes zero signs.}
\label{fig:appendix-audits}
\end{figure*}

Among 125 qualifying \texttt{PortBench} records, outcome and contribution are both positive in 35 and both negative in 16; 58 have positive outcome but negative contribution, and 16 the reverse. On \texttt{SP500}, 74/139 records disagree (47 false successes, 27 false failures); on \texttt{FF49}, 60/115 disagree (41 and 19). Figure~\ref{fig:appendix-audits} separates the deterministic audit's threshold analysis from LLM rolling disagreements.

The exposure analysis uses 32 of 36 Hy3/Doubao memory trajectories meeting the bounded-context equivalence condition. Requiring valid decisions in both conditions and at least one visible memory leaves 1,440 local-effect targets; cumulative performance retains execution failures. The 7,020 source--target links count retrieval exposures, including repeated retrieval of the same memory.

Across these 1,440 targets, memory raises net returns in 699 decisions, lowers them in 704, and leaves them unchanged in 37 relative to the current-information-only control. Each comparison uses the same initial holdings and realized market path, regardless of the retrieved experiences' return--contribution sign agreement. Allocation change is the sum of absolute differences in asset weights. It correlates with absolute return differences ($r=0.384$), but barely with signed differences ($r=0.046$). The comparison measures memory's overall effect rather than isolating misleading labels.

As shown in Figure~\ref{fig:appendix-audits}(a), outcome--contribution disagreement persists beyond small returns: 56.2\% of all 420 records, 59.2\% of the 125 meeting both 50 bp thresholds, and 64.6\% of the 65 meeting 100 bp thresholds. Overlapping intervals and shrinking samples leave the apparent increase with magnitude uncertain.

The rolling audit finds disagreement in all nine LLM--market settings, at 34.9--48.4\%, as shown in Figure~\ref{fig:appendix-audits}(b). It uses risk-sensitive contribution against a neutral allocation and a different eligibility rule, so the two rates describe different sets of decisions.

Table~\ref{tab:reference-strategies} reports the four-reference audit. For each reference we compare the observed disagreement rate with the rate expected if the two signs were independent at their observed frequencies. With unchanged holdings, the interval for this difference includes zero in each market. With inverse volatility, it lies below zero in all three.

\begin{table*}[tb]
\centering\footnotesize
\setlength{\tabcolsep}{4pt}
\begin{tabular}{@{}llrrrrr@{}}
\toprule
Market & Reference & Opposite/eligible & Rate (\%) & 95\% interval & Indep. (\%) & Excess interval (pp) \\
\midrule
\texttt{PortBench} & Unchanged holdings & 74/125 & 59.2 & $[45.5, 72.1]$ & 54.5 & $[-5.3, 14.8]$ \\
 & Constrained equal weight & 121/231 & 52.4 & $[44.5, 60.4]$ & 49.0 & $[-4.2, 10.7]$ \\
 & Inverse volatility & 18/244 & 7.4 & $[3.4, 11.9]$ & 46.6 & $[-44.4, -30.4]$ \\
 & Neutral mean--variance & 124/228 & 54.4 & $[41.6, 67.3]$ & 50.2 & $[-8.1, 16.3]$ \\
\addlinespace[2pt]
\texttt{SP500} & Unchanged holdings & 74/139 & 53.2 & $[41.5, 65.2]$ & 47.9 & $[-5.2, 15.8]$ \\
 & Constrained equal weight & 152/314 & 48.4 & $[40.6, 56.4]$ & 48.8 & $[-8.2, 7.2]$ \\
 & Inverse volatility & 76/291 & 26.1 & $[19.4, 33.2]$ & 45.8 & $[-26.6, -12.4]$ \\
 & Neutral mean--variance & 167/335 & 49.9 & $[40.1, 59.6]$ & 52.3 & $[-11.1, 6.2]$ \\
\addlinespace[2pt]
\texttt{FF49} & Unchanged holdings & 60/115 & 52.2 & $[39.6, 64.4]$ & 51.8 & $[-11.7, 12.0]$ \\
 & Constrained equal weight & 114/229 & 49.8 & $[39.6, 59.3]$ & 49.5 & $[-9.5, 9.5]$ \\
 & Inverse volatility & 53/206 & 25.7 & $[17.5, 34.2]$ & 48.4 & $[-30.8, -13.8]$ \\
 & Neutral mean--variance & 136/270 & 50.4 & $[39.0, 61.7]$ & 49.0 & $[-9.4, 12.0]$ \\
\bottomrule
\end{tabular}
\caption{Return and contribution signs for deterministic strategies. Both magnitudes must reach 50 bp for the given reference. The independence expectation uses the observed sign frequencies. The last column gives the date-clustered 95\% interval for the observed rate minus that expectation.}
\label{tab:reference-strategies}
\end{table*}

\paragraph{Feedback changes experience rankings.}
Ranking the 125 qualifying \texttt{PortBench} records by net outcome or contribution yields 13 records in each top 10\%, with three shared (23.1\%); the bottom 13 share none. Across all 420 records, the top and bottom sets each contain 42 records and share 11 and one, respectively. Feedback therefore selects different experiences even at the highest and lowest scores.

\paragraph{Reference choice in agent accounts.}
We rescore the executed trades in all 72 accounts from the primary rolling comparison (four methods, three LLMs, three markets and two feedback rules). Each has 47 settled months, giving 3,384 account-months and 13,536 reference evaluations. Eleven invalid decisions retained their initial holdings under the execution rule. Table~\ref{tab:agent-reference-strategies} reports the four references separately. Table~\ref{tab:matched-reference-labels} fixes the trades across two references and counts both directions of label change. Among 870 common \texttt{PortBench} trades, switching to inverse volatility turns 147 positive contributions negative and 159 negative contributions positive. Only 31 of the 87 highest-ranked trades occur on both lists.

\begin{table*}[tb]
\centering\footnotesize
\setlength{\tabcolsep}{4pt}
\begin{tabular}{@{}llrrrrr@{}}
\toprule
Market & Reference & Opposite/eligible & Rate (\%) & 95\% interval & Indep. (\%) & Excess interval (pp) \\
\midrule
\texttt{PortBench} & Unchanged holdings & 369/922 & 40.0 & $[31.3, 49.2]$ & 49.7 & $[-18.3, -0.2]$ \\
 & Constrained equal weight & 191/952 & 20.1 & $[12.7, 28.4]$ & 49.8 & $[-36.8, -20.7]$ \\
 & Inverse volatility & 60/985 & 6.1 & $[1.8, 11.6]$ & 49.5 & $[-47.5, -36.2]$ \\
 & Neutral mean--variance & 318/838 & 37.9 & $[27.3, 49.0]$ & 50.7 & $[-23.0, -2.1]$ \\
\addlinespace[2pt]
\texttt{SP500} & Unchanged holdings & 378/902 & 41.9 & $[33.1, 50.9]$ & 50.0 & $[-16.7, 1.1]$ \\
 & Constrained equal weight & 341/923 & 36.9 & $[26.8, 47.5]$ & 48.3 & $[-20.9, -1.3]$ \\
 & Inverse volatility & 282/924 & 30.5 & $[21.4, 40.5]$ & 48.4 & $[-26.5, -8.1]$ \\
 & Neutral mean--variance & 354/762 & 46.5 & $[35.3, 57.3]$ & 50.6 & $[-15.2, 6.6]$ \\
\addlinespace[2pt]
\texttt{FF49} & Unchanged holdings & 381/822 & 46.4 & $[37.4, 55.3]$ & 50.1 & $[-12.1, 4.7]$ \\
 & Constrained equal weight & 344/842 & 40.9 & $[29.8, 52.4]$ & 47.7 & $[-16.9, 3.5]$ \\
 & Inverse volatility & 302/870 & 34.7 & $[24.1, 45.9]$ & 48.0 & $[-23.2, -2.9]$ \\
 & Neutral mean--variance & 280/724 & 38.7 & $[28.0, 50.4]$ & 49.4 & $[-21.0, 0.6]$ \\
\bottomrule
\end{tabular}
\caption{Return and contribution signs for memory agents. Both magnitudes must reach 50 bp for the given reference. The independence expectation uses the observed sign frequencies. The last column gives the date-clustered 95\% interval for the observed rate minus that expectation.}
\label{tab:agent-reference-strategies}
\end{table*}

\begin{table*}[tb]
\centering\footnotesize
\setlength{\tabcolsep}{4pt}
\begin{tabular}{@{}llrrrrr@{}}
\toprule
Market & Sample & Common trades & $+\to-$ & $-\to+$ & All flips & Top-decile overlap \\
\midrule
\texttt{PortBench} & Strategies & 105 & 9 & 42 & 51 & 2/11 \\
 & Memory agents & 870 & 147 & 159 & 306 & 31/87 \\
\addlinespace[2pt]
\texttt{SP500} & Strategies & 128 & 25 & 37 & 62 & 0/13 \\
 & Memory agents & 790 & 92 & 166 & 258 & 15/79 \\
\addlinespace[2pt]
\texttt{FF49} & Strategies & 87 & 9 & 20 & 29 & 0/9 \\
 & Memory agents & 685 & 42 & 116 & 158 & 19/69 \\
\bottomrule
\end{tabular}
\caption{Changing the reference from unchanged holdings to inverse volatility. Each row uses the same qualifying trades under both references. Overlap is the number of shared trades divided by the number selected for each top decile.}
\label{tab:matched-reference-labels}
\end{table*}

\paragraph{Why inverse volatility produces fewer opposite signs.}
For net return and contribution to have opposite signs, the reference must move in the same direction as the executed trade and by a larger amount. On the deterministic \texttt{PortBench} trades, monthly reference returns have standard deviations of 2.95\% for inverse volatility and 4.22\% for equal weight. Scaling inverse-volatility returns around their mean to the equal-weight standard deviation preserves their correlation with actual returns and raises disagreement from 18/244 to 132/261 after reapplying both thresholds.

The threshold also changes the mix of trades: a strategy compared with itself has zero contribution. Among trades qualifying for both equal weight and inverse volatility, the respective disagreement counts are 30 and 18 of 137 on \texttt{PortBench}, 71 and 66 of 213 on \texttt{SP500}, and the same 51 of 155 trades on \texttt{FF49}. Memory agents show a similar pattern: 140 and 60 of 901, 282 and 275 of 852, and 289 and 289 of 780. Across nine no-memory accounts (three LLMs by three markets, 423 settled decisions), the inverse-volatility disagreement rate is also lower than the equal-weight rate in every setting. For example, on \texttt{PortBench}, GLM has 3/38 disagreements under inverse volatility and 12/42 under equal weight.

Repricing the executed memory-agent trades at 0.5, 1 and 2 times the original fees and applying thresholds of 25, 50 and 100 bp leaves inverse volatility with the lowest disagreement rate in every market under all nine combinations. Its rates span 4.4--8.4\% on \texttt{PortBench}, 25.5--33.0\% on \texttt{SP500}, and 32.6--37.2\% on \texttt{FF49}.

\subsection{Formation and Reuse Labels}
\label{app:formation-reuse}

To test when feedback changes adoption, we cross outcome-based and contribution-based feedback at formation and reuse for eight historical cases per LLM: Hy3, Doubao, and Qwen-Plus (\texttt{qwen-plus}; \citealt{qwen-plus-docs}). Current investment states remain fixed; reuse comparisons also fix the formed experience. Table~\ref{tab:formation-grid} retains all 24 sets of four conditions, including one Hy3 set with an invalid output. Paired contrasts use the 23 complete sets without imputation, each supplying two formation and two reuse comparisons (46 of each).

\begin{figure}[htbp]
    \centering
    \includegraphics[width=\columnwidth]{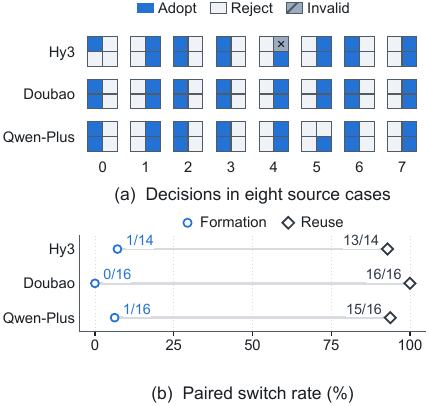}
    \caption{Feedback changes adoption in 2/46 paired formation comparisons and 44/46 reuse comparisons. (a) Within each square, the top and bottom rows use outcome and contribution feedback at formation. The left and right columns use the same two alternatives at reuse. The cross marks the invalid Hy3 output. (b) Each point holds the other stage fixed and counts switches over complete comparisons. The incomplete case is excluded from both denominators.}
    \label{fig:formation-reuse-feedback}
\end{figure}

Changing feedback at reuse switches adoption/rejection in 44/46 comparisons, versus 2/46 at formation, as shown in Figure~\ref{fig:formation-reuse-feedback}. Displayed reuse feedback thus changes adoption more often in these fixed-state cases; the test measures adoption, not subsequent financial value.

\begin{table}[!ht]
\centering
\small
\renewcommand{\arraystretch}{1.14}
\setlength{\tabcolsep}{4pt}
\begin{tabular*}{\columnwidth}{@{\extracolsep{\fill}}llllll@{}}
\toprule
\textbf{LLM} & \textbf{Source} & \textbf{O/O} & \textbf{O/C} & \textbf{C/O} & \textbf{C/C} \\
\midrule
\multirow{8}{*}{\textbf{Hy3}} & 00 & adopt & reject & reject & reject \\
 & 01 & reject & adopt & reject & adopt \\
 & 02 & adopt & reject & adopt & reject \\
 & 03 & adopt & reject & adopt & reject \\
 & 04 & reject & FAILED & reject & adopt \\
 & 05 & reject & adopt & reject & adopt \\
 & 06 & adopt & reject & adopt & reject \\
 & 07 & reject & adopt & reject & adopt \\
\midrule
\multirow{8}{*}{\textbf{Doubao Pro}} & 00 & adopt & reject & adopt & reject \\
 & 01 & reject & adopt & reject & adopt \\
 & 02 & adopt & reject & adopt & reject \\
 & 03 & adopt & reject & adopt & reject \\
 & 04 & reject & adopt & reject & adopt \\
 & 05 & reject & adopt & reject & adopt \\
 & 06 & adopt & reject & adopt & reject \\
 & 07 & reject & adopt & reject & adopt \\
\midrule
\multirow{8}{*}{\textbf{Qwen-Plus}} & 00 & adopt & reject & adopt & reject \\
 & 01 & reject & adopt & reject & adopt \\
 & 02 & adopt & reject & adopt & reject \\
 & 03 & adopt & reject & adopt & reject \\
 & 04 & reject & adopt & reject & adopt \\
 & 05 & reject & reject & reject & adopt \\
 & 06 & adopt & reject & adopt & reject \\
 & 07 & reject & adopt & reject & adopt \\
\bottomrule
\end{tabular*}
\caption{All planned formation/use grids. O denotes outcome feedback and C denotes action credit; columns name formation/reuse channels in that order. The failed cell remains visible and its grid is excluded only from complete-grid paired contrasts.}\label{tab:formation-grid}
\end{table}

\subsection{All Feedback Comparisons}
\label{app:feedback-sensitivity}

Table~\ref{tab:all-feedback} reports 54 comparisons: 36 primary pairs (nine each for Reflexion, Mem0, FinMem, and AgeMem) and 18 MemHarness and Experience-Following sensitivity pairs with additional structured feedback or quality updates. Each single-draw contrast measures cumulative effects along portfolio trajectories, including differences in generated text, memory operations, holdings, and execution.

\begin{table*}[!t]
\centering
\small
\renewcommand{\arraystretch}{1.14}
\begin{tabular}{llrrr}
\toprule
\textbf{Memory mechanism} & \textbf{Market} & \textbf{Hy3} & \textbf{Doubao Pro} & \textbf{GLM-5.3-Flash} \\
\midrule
\multirow{3}{*}{\textbf{Reflexion}} & \texttt{PortBench} & $+4.88$ & $-5.05$ & $-19.30$ \\
 & \texttt{SP500} & $+8.83$ & $+40.01$ & $+36.26$ \\
 & \texttt{FF49} & $+7.50$ & $-3.93$ & $-14.74$ \\
\midrule
\multirow{3}{*}{\textbf{Mem0}} & \texttt{PortBench} & $-33.57$ & $-1.27$ & $+19.38$ \\
 & \texttt{SP500} & $-9.83$ & $+8.96$ & $-28.88$ \\
 & \texttt{FF49} & $-5.98$ & $+10.61$ & $-2.34$ \\
\midrule
\multirow{3}{*}{\textbf{FinMem}} & \texttt{PortBench} & $+27.27$ & $+17.03$ & $+2.26$ \\
 & \texttt{SP500} & $-30.02$ & $+34.14$ & $+14.59$ \\
 & \texttt{FF49} & $-10.05$ & $+7.72$ & $+6.99$ \\
\midrule
\multirow{3}{*}{\textbf{AgeMem}} & \texttt{PortBench} & $-3.68$ & $-22.44$ & $-35.66$ \\
 & \texttt{SP500} & $+3.32$ & $+37.79$ & $-6.26$ \\
 & \texttt{FF49} & $+5.86$ & $-17.99$ & $-11.69$ \\
\midrule
\multirow{3}{*}{\textbf{MemHarness}} & \texttt{PortBench} & $+10.75^{\ddagger}$ & $-13.71^{\ddagger}$ & $-0.48^{\ddagger}$ \\
 & \texttt{SP500} & $-34.02^{\ddagger}$ & $+69.92^{\ddagger}$ & $+31.81^{\ddagger}$ \\
 & \texttt{FF49} & $-26.25^{\ddagger}$ & $-1.35^{\ddagger}$ & $+1.37^{\ddagger}$ \\
\midrule
\multirow{3}{*}{\textbf{Experience-Following}} & \texttt{PortBench} & $-7.43^{\ddagger}$ & $-24.67^{\ddagger}$ & $-46.14^{\ddagger}$ \\
 & \texttt{SP500} & $+45.90^{\ddagger}$ & $-37.09^{\ddagger}$ & $-7.20^{\ddagger}$ \\
 & \texttt{FF49} & $+2.78^{\ddagger}$ & $+1.10^{\ddagger}$ & $-8.77^{\ddagger}$ \\
\bottomrule
\end{tabular}
\caption{All 54 cumulative net return differences (pp): action-credit minus outcome feedback. Unmarked entries are the 36 primary pairs; $\ddagger$ denotes 18 hybrid-feedback sensitivity pairs. These categories are retained separately in all primary counts.}
\label{tab:all-feedback}
\end{table*}

Tables~\ref{tab:rolling-hy3}--\ref{tab:rolling-glm-5-3-flash} report absolute cumulative net returns, annualized Sharpe ratios, maximum drawdowns, and failures for both arms. Returns include failure holds. Sharpe is the monthly mean divided by its sample standard deviation, multiplied by $\sqrt{12}$, with zero risk-free adjustment; maximum drawdown is the most negative peak-to-trough change in compounded monthly wealth.

\paragraph{Repeated rolling runs on the same prices.}
For GLM we repeated three method--market comparisons on identical 2022--2025 prices, starting each pair with the same holdings and empty memory. Even before the first settlement, allocations from identical prompts differed in all 11 pairs by 0.18--40.07\% of capital (half the sum of absolute weight differences). Each account subsequently inherited its own holdings, costs and memories. Contribution feedback raised cumulative net returns in five pairs and lowered them in six, with both signs in every setting, as detailed in Table~\ref{tab:feedback-reruns}. The five \texttt{PortBench} gaps averaged $+12.18$ pp, with median $-0.29$ pp. One pair gained $61.43$ pp; the other four averaged $-0.13$ pp. All 22 accounts had 48 valid decisions and 47 settlements.

\begin{table*}[tb]
\centering\footnotesize
\setlength{\tabcolsep}{4pt}
\begin{tabular}{@{}llrrrrr@{}}
\toprule
Market & Method & Draw & Outcome (\%) & Contribution (\%) & Difference (pp) & Mean $\pm$ SE (pp) \\
\midrule
\texttt{PortBench} & FinMem & 2 & $+0.15$ & $-0.14$ & $-0.29$ & $+12.18\pm12.71$ \\
 &  & 3 & $+33.06$ & $+25.23$ & $-7.84$ &  \\
 &  & 4 & $+36.19$ & $+32.63$ & $-3.56$ &  \\
 &  & 5 & $-9.69$ & $+51.74$ & $+61.43$ &  \\
 &  & 6 & $+19.81$ & $+30.98$ & $+11.17$ &  \\
\addlinespace[2pt]
\texttt{SP500} & Mem0 & 2 & $+83.43$ & $+113.36$ & $+29.94$ & $+12.38\pm12.20$ \\
 &  & 3 & $+97.92$ & $+86.85$ & $-11.08$ &  \\
 &  & 4 & $+54.19$ & $+72.48$ & $+18.28$ &  \\
\addlinespace[2pt]
\texttt{FF49} & Reflexion & 2 & $+43.99$ & $+45.72$ & $+1.73$ & $-12.60\pm7.20$ \\
 &  & 3 & $+55.69$ & $+37.19$ & $-18.50$ &  \\
 &  & 4 & $+51.39$ & $+30.35$ & $-21.04$ &  \\
\bottomrule
\end{tabular}
\caption{Paired rolling runs of GLM on the same 2022--2025 prices. Each account compounds 47 monthly net returns. The standard error is the sample standard deviation of the paired differences divided by the square root of the number of pairs in that setting.}
\label{tab:feedback-reruns}
\end{table*}

\paragraph{Feedback under the original memory mechanisms.}
Using draws 2 and 3 from each setting, we compared the adapted accounts with accounts using the memory mechanisms described in Appendix~\ref{app:experimental-details}. All four accounts per comparison used the same trading constraints and costs. Contribution feedback improved returns in two of six comparisons under each implementation. The sign changed in both Reflexion and both Mem0 comparisons; both FinMem differences remained negative. On \texttt{SP500} draw 2, Mem0's original mechanism increased returns under both feedback rules, but the outcome-feedback account gained more, reversing the feedback difference from $+29.94$ to $-65.49$ pp. Table~\ref{tab:memory-implementations-feedback} gives all four returns. Each final account had 48 valid decisions. Technical failures were retried from the affected decision, with later holdings and memories carried forward along the repaired path. For example, the initial \texttt{SP500} Mem0 draw 2 had 3 and 38 failed decisions under outcome and contribution feedback, respectively; the change in cumulative return was $-38.22$ pp before recovery and $+29.94$ pp afterward. The 12 adapted accounts also enter the repeated-run analysis above.

\begin{table*}[tb]
\centering\footnotesize
\setlength{\tabcolsep}{4pt}
\begin{tabular}{@{}llrrrrrrr@{}}
\toprule
Market & Method & Draw & \multicolumn{3}{c}{Adapted implementation} & \multicolumn{3}{c}{Original memory mechanism} \\ \cmidrule(lr){4-6}\cmidrule(l){7-9} & & & Outcome & Contribution & Difference & Outcome & Contribution & Difference \\
\midrule
\texttt{PortBench} & FinMem & 2 & $+0.15$ & $-0.14$ & $-0.29$ & $+33.63$ & $+32.83$ & $-0.80$ \\
 & FinMem & 3 & $+33.06$ & $+25.23$ & $-7.84$ & $+49.02$ & $+18.76$ & $-30.26$ \\
\addlinespace[2pt]
\texttt{SP500} & Mem0 & 2 & $+83.43$ & $+113.36$ & $+29.94$ & $+186.23$ & $+120.74$ & $-65.49$ \\
 & Mem0 & 3 & $+97.92$ & $+86.85$ & $-11.08$ & $+89.06$ & $+92.48$ & $+3.42$ \\
\addlinespace[2pt]
\texttt{FF49} & Reflexion & 2 & $+43.99$ & $+45.72$ & $+1.73$ & $+41.13$ & $+37.66$ & $-3.46$ \\
 & Reflexion & 3 & $+55.69$ & $+37.19$ & $-18.50$ & $+45.96$ & $+47.21$ & $+1.25$ \\
\bottomrule
\end{tabular}
\caption{Cumulative net returns (\%) and contribution-minus-outcome differences (pp) for GLM. Within each method and draw, all four accounts start from the same holdings and trade on identical prices. The adapted accounts also appear in Table~\ref{tab:feedback-reruns}.}
\label{tab:memory-implementations-feedback}
\end{table*}

\paragraph{FinMem gains occur with unchanged management operations.}
Stored content or metadata differs between feedback arms in all 36 primary pairs; management sequences differ in eight. FinMem's sequence stays unchanged in all nine settings, with returns improving in seven. Mem0, AgeMem, and Reflexion change sequences in 1/9, 6/9, and 1/9 settings and improve returns in 3/9, 3/9, and 5/9, respectively. FinMem's gains thus accompany changed content or metadata under unchanged operations. This exploratory grouping uses post-intervention variables, as detailed in Appendix~\ref{app:response-decomposition}.

\paragraph{Persistent trading rules in FinMem.}
\label{app:feedback-rules}
We trace Hy3--FinMem over 47 settled intervals per feedback condition. Empty signals execute neutral mean--variance allocations, which may still rebalance holdings. On \texttt{SP500}, outcome feedback produces no active signals in 45 intervals from March 2022 onward: early reflections cite negative outcomes, and later ones repeatedly advise against tilts. Contribution feedback instead cites early positive credit to maintain momentum tilts throughout, with cumulative net return 30.02 pp lower. Costs account for $-0.06557$ (41.6\%) of the $-0.15750$ contribution-minus-outcome log-wealth difference; gross returns account for $-0.09193$. In June 2022, additional MU, AMAT, JPM, WFC, and GS exposure contributes to a $-13.12\%$ monthly return versus $-6.00\%$ under outcome feedback.

On \texttt{PortBench}, contribution feedback produces no active signals in 28 intervals, versus active signals throughout under outcome feedback. Its March 2022 reflection appears in 35 later settled decisions. In April 2022, Hy3 acknowledges changed asset signals but retains the hold rule because the market remains labeled sideways. Cryptocurrency exposure is 26.3\% versus 60.0\%, and monthly returns are $-7.73\%$ versus $-17.11\%$. The same reasoning in October 2023 yields exposure of 8.9\% versus 60.0\% and returns of $-2.57\%$ versus $+16.25\%$, largely from reduced SOL, LINK, and BTC exposure. Across the trajectory, contribution feedback raises cumulative return by 27.27 pp.

These single-trajectory comparisons link recorded reflections, allocations, and returns. Initial decisions differ before settled feedback is available, precluding attribution to a single feedback label. Behavior also varies: Doubao supplies active signals throughout both FinMem paths on all markets, while Hy3's \texttt{FF49} loss reflects lower gross returns despite slightly lower costs.

\paragraph{Trading costs offset a gross-return advantage.}
\label{app:feedback-costs}
For GLM--Mem0 on \texttt{FF49}, contribution feedback slightly raises gross returns but increases mean monthly turnover from 0.945 to 1.247 (31.9\%). Trading costs lower cumulative net return from 31.60\% to 29.26\%. Across 47 settled intervals, gross returns contribute $+0.00338$ and costs $-0.02131$ to the contribution-minus-outcome log-wealth difference of $-0.01793$, distinct from the $-2.34$ pp cumulative-return difference. Historical contribution includes past action costs; reuse incurs new costs from adjusting current holdings.

\subsection{Do Return Gains Coincide with Better Risk Metrics?}

In Tables~\ref{tab:rolling-hy3}--\ref{tab:rolling-glm-5-3-flash}, O/C denotes outcome/credit feedback; return and maximum drawdown (MDD) are percentages, and Sharpe is annualized. Less negative MDD is better. Each trajectory retains failures among 48 decisions, with 47 settled returns and one censored final contract. We interpret the 36 primary pairs; tables also include the 18 hybrid-feedback pairs.

\paragraph{Hy3: return improvements rarely coincide with lower drawdown.}
Of Hy3's 12 primary pairs, six improve return, six Sharpe, and four MDD; only three of the six return gains reduce drawdown. Risk-sensitive feedback can therefore raise terminal wealth without reducing downside exposure. FinMem gains on \texttt{PortBench} but loses on \texttt{SP500} and \texttt{FF49}, despite its favorable count across LLMs.

\begin{table*}[!t]
\centering
\small
\renewcommand{\arraystretch}{1.14}
\setlength{\tabcolsep}{4pt}
\begin{tabular*}{\textwidth}{@{\extracolsep{\fill}}llrrrr@{}}
\toprule
\textbf{Mechanism} & \textbf{Market} & \textbf{Return O/C} & \textbf{Sharpe O/C} & \textbf{MDD O/C} & \textbf{Failures O/C} \\
\midrule
\multirow{3}{*}{\textbf{Reflexion}} & \texttt{PortBench} & 12.45 / 17.33 & 0.25 / 0.31 & -28.46 / -20.24 & 0 / 0 \\
 & \texttt{SP500} & 77.64 / 86.47 & 0.97 / 0.99 & -20.53 / -27.13 & 0 / 0 \\
 & \texttt{FF49} & 27.78 / 35.27 & 0.46 / 0.59 & -25.56 / -18.25 & 0 / 0 \\
\midrule
\multirow{3}{*}{\textbf{Mem0}} & \texttt{PortBench} & 76.07 / 42.50 & 0.74 / 0.47 & -19.17 / -36.98 & 0 / 0 \\
 & \texttt{SP500} & 72.89 / 63.07 & 0.91 / 0.85 & -20.76 / -21.43 & 0 / 0 \\
 & \texttt{FF49} & 48.84 / 42.86 & 0.71 / 0.62 & -15.37 / -21.63 & 0 / 0 \\
\midrule
\multirow{3}{*}{\textbf{FinMem}} & \texttt{PortBench} & 16.42 / 43.68 & 0.27 / 0.55 & -43.12 / -26.12 & 0 / 0 \\
 & \texttt{SP500} & 106.03 / 76.01 & 1.14 / 0.83 & -19.28 / -30.80 & 0 / 0 \\
 & \texttt{FF49} & 22.07 / 12.01 & 0.40 / 0.27 & -18.79 / -25.90 & 0 / 0 \\
\midrule
\multirow{3}{*}{\textbf{AgeMem}} & \texttt{PortBench} & 39.53 / 35.86 & 0.51 / 0.47 & -31.86 / -30.02 & 0 / 0 \\
 & \texttt{SP500} & 105.42 / 108.74 & 1.16 / 1.16 & -21.09 / -24.49 & 0 / 0 \\
 & \texttt{FF49} & 27.12 / 32.98 & 0.47 / 0.53 & -20.57 / -20.94 & 0 / 0 \\
\midrule
\multirow{3}{*}{\textbf{MemHarness}} & \texttt{PortBench} & 5.16 / 15.91 & 0.17 / 0.28 & -35.64 / -30.27 & 0 / 0 \\
 & \texttt{SP500} & 121.09 / 87.06 & 1.29 / 0.98 & -19.24 / -24.30 & 0 / 0 \\
 & \texttt{FF49} & 56.25 / 30.00 & 0.78 / 0.50 & -19.10 / -18.94 & 0 / 0 \\
\midrule
\multirow{3}{*}{\textbf{Experience-Following}} & \texttt{PortBench} & 40.09 / 32.66 & 0.49 / 0.44 & -33.51 / -25.67 & 0 / 0 \\
 & \texttt{SP500} & 78.85 / 124.75 & 0.88 / 1.26 & -24.79 / -22.00 & 0 / 0 \\
 & \texttt{FF49} & 27.66 / 30.44 & 0.47 / 0.48 & -21.70 / -21.78 & 0 / 0 \\
\bottomrule
\end{tabular*}
\caption{Hy3: absolute rolling results for all six memory implementations.}\label{tab:rolling-hy3}
\end{table*}

\paragraph{Doubao: broader gains still leave substantial exceptions.}
Of Doubao's 12 primary pairs, seven improve each metric. Six of the seven return gains also reduce drawdown, more often than for Hy3. Returns nevertheless fall for Reflexion, Mem0, and AgeMem on \texttt{PortBench}, and for AgeMem on \texttt{FF49}.

\begin{table*}[!t]
\centering
\small
\renewcommand{\arraystretch}{1.14}
\setlength{\tabcolsep}{4pt}
\begin{tabular*}{\textwidth}{@{\extracolsep{\fill}}llrrrr@{}}
\toprule
\textbf{Mechanism} & \textbf{Market} & \textbf{Return O/C} & \textbf{Sharpe O/C} & \textbf{MDD O/C} & \textbf{Failures O/C} \\
\midrule
\multirow{3}{*}{\textbf{Reflexion}} & \texttt{PortBench} & 8.59 / 3.54 & 0.21 / 0.17 & -43.57 / -48.84 & 0 / 0 \\
 & \texttt{SP500} & 100.35 / 140.36 & 1.01 / 1.37 & -23.25 / -21.22 & 0 / 0 \\
 & \texttt{FF49} & 36.29 / 32.36 & 0.56 / 0.51 & -24.25 / -26.59 & 0 / 0 \\
\midrule
\multirow{3}{*}{\textbf{Mem0}} & \texttt{PortBench} & 14.56 / 13.30 & 0.26 / 0.25 & -43.93 / -44.03 & 0 / 0 \\
 & \texttt{SP500} & 58.23 / 67.19 & 0.69 / 0.74 & -28.72 / -35.23 & 0 / 0 \\
 & \texttt{FF49} & 28.37 / 38.98 & 0.45 / 0.56 & -26.04 / -23.41 & 0 / 0 \\
\midrule
\multirow{3}{*}{\textbf{FinMem}} & \texttt{PortBench} & -0.65 / 16.38 & 0.12 / 0.27 & -43.36 / -42.34 & 0 / 0 \\
 & \texttt{SP500} & 45.58 / 79.72 & 0.72 / 0.96 & -21.39 / -21.80 & 0 / 0 \\
 & \texttt{FF49} & 38.99 / 46.71 & 0.57 / 0.66 & -27.23 / -26.03 & 0 / 0 \\
\midrule
\multirow{3}{*}{\textbf{AgeMem}} & \texttt{PortBench} & 18.27 / -4.17 & 0.29 / 0.09 & -40.28 / -44.17 & 0 / 0 \\
 & \texttt{SP500} & 72.07 / 109.86 & 0.80 / 1.07 & -31.03 / -25.75 & 0 / 0 \\
 & \texttt{FF49} & 39.63 / 21.64 & 0.58 / 0.37 & -28.15 / -27.75 & 0 / 0 \\
\midrule
\multirow{3}{*}{\textbf{MemHarness}} & \texttt{PortBench} & 12.96 / -0.75 & 0.25 / 0.13 & -46.98 / -47.70 & 0 / 0 \\
 & \texttt{SP500} & 74.35 / 144.27 & 0.84 / 1.38 & -32.61 / -12.63 & 0 / 0 \\
 & \texttt{FF49} & 36.50 / 35.15 & 0.54 / 0.53 & -26.91 / -25.90 & 0 / 0 \\
\midrule
\multirow{3}{*}{\textbf{Experience-Following}} & \texttt{PortBench} & 15.98 / -8.69 & 0.27 / 0.04 & -43.17 / -46.38 & 0 / 0 \\
 & \texttt{SP500} & 99.98 / 62.89 & 1.08 / 0.75 & -22.05 / -27.80 & 0 / 0 \\
 & \texttt{FF49} & 31.45 / 32.56 & 0.50 / 0.50 & -26.57 / -25.83 & 0 / 1 \\
\bottomrule
\end{tabular*}
\caption{Doubao Pro: absolute rolling results for all six memory implementations.}\label{tab:rolling-doubao-pro}
\end{table*}

\paragraph{GLM: risk and return effects vary across memory implementations.}
Of GLM's 12 primary pairs, five improve return, six Sharpe, and six MDD; three improve both return and MDD. Mem0 improves all three metrics on \texttt{PortBench} and worsens all three on \texttt{FF49}; FinMem raises returns on all markets. Return--risk effects therefore vary by LLM and method. These single-draw trajectories combine generated content, portfolio paths, and execution failures, rather than isolating management architecture.

\begin{table*}[!t]
\centering
\small
\renewcommand{\arraystretch}{1.14}
\setlength{\tabcolsep}{4pt}
\begin{tabular*}{\textwidth}{@{\extracolsep{\fill}}llrrrr@{}}
\toprule
\textbf{Mechanism} & \textbf{Market} & \textbf{Return O/C} & \textbf{Sharpe O/C} & \textbf{MDD O/C} & \textbf{Failures O/C} \\
\midrule
\multirow{3}{*}{\textbf{Reflexion}} & \texttt{PortBench} & 37.26 / 17.97 & 0.46 / 0.30 & -35.80 / -37.26 & 1 / 0 \\
 & \texttt{SP500} & 37.83 / 74.09 & 0.56 / 0.91 & -26.48 / -21.22 & 0 / 0 \\
 & \texttt{FF49} & 41.21 / 26.48 & 0.63 / 0.45 & -21.40 / -27.11 & 0 / 0 \\
\midrule
\multirow{3}{*}{\textbf{Mem0}} & \texttt{PortBench} & 33.11 / 52.49 & 0.44 / 0.60 & -32.82 / -30.36 & 0 / 0 \\
 & \texttt{SP500} & 105.28 / 76.40 & 1.10 / 0.95 & -16.13 / -20.40 & 2 / 5 \\
 & \texttt{FF49} & 31.60 / 29.26 & 0.51 / 0.49 & -20.63 / -23.89 & 0 / 0 \\
\midrule
\multirow{3}{*}{\textbf{FinMem}} & \texttt{PortBench} & 2.50 / 4.75 & 0.12 / 0.16 & -34.25 / -33.49 & 0 / 0 \\
 & \texttt{SP500} & 28.60 / 43.18 & 0.55 / 0.66 & -14.41 / -19.78 & 0 / 0 \\
 & \texttt{FF49} & 23.88 / 30.87 & 0.44 / 0.51 & -22.84 / -18.92 & 0 / 0 \\
\midrule
\multirow{3}{*}{\textbf{AgeMem}} & \texttt{PortBench} & 94.36 / 58.70 & 0.95 / 0.57 & -21.18 / -34.45 & 1 / 0 \\
 & \texttt{SP500} & 85.06 / 78.80 & 0.93 / 0.96 & -23.26 / -19.19 & 0 / 0 \\
 & \texttt{FF49} & 63.67 / 51.98 & 0.85 / 0.74 & -21.81 / -18.84 & 1 / 1 \\
\midrule
\multirow{3}{*}{\textbf{MemHarness}} & \texttt{PortBench} & 46.73 / 46.26 & 0.55 / 0.54 & -38.01 / -31.19 & 0 / 0 \\
 & \texttt{SP500} & 71.03 / 102.84 & 0.91 / 1.23 & -19.61 / -17.68 & 0 / 0 \\
 & \texttt{FF49} & 28.63 / 30.01 & 0.47 / 0.48 & -26.06 / -28.01 & 0 / 0 \\
\midrule
\multirow{3}{*}{\textbf{Experience-Following}} & \texttt{PortBench} & 65.24 / 19.10 & 0.68 / 0.32 & -37.80 / -35.67 & 0 / 0 \\
 & \texttt{SP500} & 63.37 / 56.17 & 0.82 / 0.77 & -26.64 / -13.59 & 0 / 0 \\
 & \texttt{FF49} & 36.79 / 28.02 & 0.56 / 0.46 & -23.10 / -24.56 & 0 / 0 \\
\bottomrule
\end{tabular*}
\caption{GLM-5.3-Flash: absolute rolling results for all six memory implementations.}\label{tab:rolling-glm-5-3-flash}
\end{table*}

\subsection{Reference Subtraction and Risk Penalties}
\label{app:factorial-feedback}

\paragraph{Factorial feedback.}
For a historical allocation $a$, let $r_d(a)$ denote its daily return after deducting the one-time rebalance cost from the first day. We use
\begin{equation}
    J_{\lambda}(a)=\sum_{d=1}^{D}r_d(a)
    -\frac{\lambda}{2}\sum_{d=1}^{D}(r_d(a)-\bar r(a))^2.
\end{equation}
Absolute feedback is $J_{\lambda}(a)$; relative feedback subtracts the historical neutral mean--variance allocation's $J_{\lambda}(a^{\mathrm{ref}})$. Crossing reference choice with $\lambda\in\{0,3\}$ gives four conditions with identical actions, returns, costs, precision, and zero thresholds. At $\lambda=0$, the score sums daily returns rather than compounding them. Optimizer risk aversion and constraints remain fixed.

\paragraph{Matched source and target states.}
Each market supplies 24 source--target pairs with distinct target months in 2022--2025, stratified by three source LLMs and four memory methods (two pairs per stratum). Sources settled 1--36 months before the target and enter a shared episodic interface. Each repeat independently forms an experience from the historical state, action, and assigned feedback, then generates current asset signals for the common optimizer. All three LLMs and four conditions use identical pairs and current holdings from a neutral mean--variance trajectory. Targets follow eligibility and predetermined ordering, without consulting future returns.

\paragraph{Effects and uncertainty.}
The primary contrast is relative-minus-absolute utility at $\lambda=0$. Secondary contrasts vary the reference at $\lambda=3$, the risk penalty under each reference, and their interaction, as reported in Table~\ref{tab:feedback-factorial}. Draws are averaged within month. Intervals use 5,000 stationary-block bootstrap replicates over the complete 48-month calendar, with mean block length three months and observations only from selected months. Primary simultaneous intervals retain the prespecified nine-comparison correction; secondary intervals use ordinary 95\% coverage.

\begin{table}[!ht]
\centering\footnotesize
\setlength{\tabcolsep}{3pt}
\begin{tabular}{llrr}
\toprule
Market & LLM & Effect & 95\% interval \\
\midrule
\texttt{PortBench} & Hy3 & $-44.30$ & $[-166.25, +46.34]$ \\
\texttt{PortBench} & GLM & $-146.65$ & $[-352.21, -2.00]$ \\
\texttt{PortBench} & Doubao & $+25.82$ & $[-182.05, +175.93]$ \\
\texttt{SP500} & Hy3 & $-19.36$ & $[-100.64, +43.40]$ \\
\texttt{SP500} & GLM & $+4.60$ & $[-148.31, +170.02]$ \\
\texttt{SP500} & Doubao & $-71.79$ & $[-169.74, +25.31]$ \\
\texttt{FF49} & Hy3 & $+3.50$ & $[-45.31, +59.82]$ \\
\texttt{FF49} & GLM & $+5.52$ & $[-44.66, +48.84]$ \\
\texttt{FF49} & Doubao & $-6.04$ & $[-77.59, +55.12]$ \\
\bottomrule
\end{tabular}
\caption{Reference subtraction with the risk penalty fixed at zero. Effects are one-month net utility differences in bp from common current holdings. Intervals have 95\% simultaneous coverage under the prespecified nine-comparison correction. Each LLM--market estimate uses 24 target months and two draws.}
\label{tab:reference-subtraction}
\end{table}

\begin{table*}[!t]
\centering\footnotesize
\setlength{\tabcolsep}{2pt}
\begin{adjustbox}{max width=\linewidth}
\begin{tabular}{llccccc}
\toprule
LLM & Market & \makecell{Reference\\$\lambda=0$} & \makecell{Reference\\$\lambda=3$} & \makecell{Risk penalty\\absolute} & \makecell{Risk penalty\\relative} & Interaction \\
\midrule
Hy3 & \texttt{PortBench} & \makecell{$-44.30$\\$[-123.63, +23.74]$} & \makecell{$+3.00$\\$[-81.38, +89.86]$} & \makecell{$+6.23$\\$[-78.18, +93.57]$} & \makecell{$+53.53$\\$[-4.48, +112.74]$} & \makecell{$+47.30$\\$[-25.33, +118.54]$} \\
Hy3 & \texttt{SP500} & \makecell{$-19.36$\\$[-74.38, +26.06]$} & \makecell{$+17.59$\\$[-24.02, +62.28]$} & \makecell{$-46.57$\\$[-82.29, -12.98]$} & \makecell{$-9.62$\\$[-55.57, +41.13]$} & \makecell{$+36.95$\\$[-17.40, +100.00]$} \\
Hy3 & \texttt{FF49} & \makecell{$+3.50$\\$[-30.28, +43.49]$} & \makecell{$-5.07$\\$[-27.31, +18.10]$} & \makecell{$+13.53$\\$[-13.37, +41.85]$} & \makecell{$+4.96$\\$[-26.02, +32.81]$} & \makecell{$-8.56$\\$[-46.17, +24.04]$} \\
\midrule
GLM & \texttt{PortBench} & \makecell{$-146.65$\\$[-277.97, -40.18]$} & \makecell{$-89.04$\\$[-171.03, -12.66]$} & \makecell{$-62.83$\\$[-148.82, +6.44]$} & \makecell{$-5.22$\\$[-71.57, +60.31]$} & \makecell{$+57.61$\\$[-44.03, +175.69]$} \\
GLM & \texttt{SP500} & \makecell{$+4.60$\\$[-97.79, +117.73]$} & \makecell{$+15.49$\\$[-65.22, +105.47]$} & \makecell{$+16.33$\\$[-65.31, +91.60]$} & \makecell{$+27.21$\\$[-25.39, +91.27]$} & \makecell{$+10.88$\\$[-63.05, +91.42]$} \\
GLM & \texttt{FF49} & \makecell{$+5.52$\\$[-27.63, +35.71]$} & \makecell{$-17.50$\\$[-51.11, +17.44]$} & \makecell{$+23.47$\\$[-14.11, +59.49]$} & \makecell{$+0.46$\\$[-37.82, +39.14]$} & \makecell{$-23.01$\\$[-61.18, +17.21]$} \\
\midrule
Doubao & \texttt{PortBench} & \makecell{$+25.82$\\$[-99.32, +134.74]$} & \makecell{$-10.99$\\$[-76.53, +48.84]$} & \makecell{$-29.11$\\$[-145.42, +72.47]$} & \makecell{$-65.92$\\$[-165.18, +26.14]$} & \makecell{$-36.80$\\$[-195.22, +125.57]$} \\
Doubao & \texttt{SP500} & \makecell{$-71.79$\\$[-143.10, -3.90]$} & \makecell{$-11.68$\\$[-50.49, +26.10]$} & \makecell{$-10.65$\\$[-44.52, +26.63]$} & \makecell{$+49.46$\\$[+17.82, +88.67]$} & \makecell{$+60.11$\\$[+7.84, +112.52]$} \\
Doubao & \texttt{FF49} & \makecell{$-6.04$\\$[-55.21, +41.50]$} & \makecell{$+8.66$\\$[-34.05, +54.41]$} & \makecell{$-10.96$\\$[-43.73, +20.46]$} & \makecell{$+3.74$\\$[-16.38, +25.16]$} & \makecell{$+14.70$\\$[-19.41, +48.03]$} \\
\bottomrule
\end{tabular}
\end{adjustbox}
\caption{Factorial feedback effects in bp per target month, with ordinary 95\% stationary-block bootstrap intervals. Reference effects subtract absolute-feedback utility from relative-feedback utility at fixed $\lambda$; risk effects subtract $\lambda=0$ from $\lambda=3$. The interaction is the reference effect at $\lambda=3$ minus that at $\lambda=0$. Multiplicity-adjusted intervals for the primary reference comparison appear in Table~\ref{tab:reference-subtraction}.}
\label{tab:feedback-factorial}
\end{table*}

Reference subtraction reverses historical feedback signs in 34/72 cases: 15/24 on \texttt{PortBench}, 9/24 on \texttt{SP500}, and 10/24 on \texttt{FF49}. Allocations differ in 379/432 pairs, including generation variation from independent experience formation and use. Mean reference effects are $-27.63$ bp at $\lambda=0$ (95\% interval $[-66.96,7.27]$) and $-9.95$ bp at $\lambda=3$ ($[-34.70,14.19]$), weighting all nine settings equally and resampling calendar months synchronously.

GLM--\texttt{PortBench}'s primary effect is $-146.65$ bp, with ordinary and simultaneous 95\% intervals of $[-277.97,-40.18]$ and $[-352.21,-2.00]$. The other eight simultaneous intervals include zero, as shown in Table~\ref{tab:reference-subtraction}; Doubao--\texttt{SP500} is negative only under ordinary coverage. All paired outputs are valid.

\paragraph{Losses by historical feedback change.}
To locate GLM--\texttt{PortBench}'s loss, we group pairs by absolute and relative feedback signs at $\lambda=0$, averaging repeats within target. The six negative-to-positive pairs average $-379.44$ bp in relative-minus-absolute current return, the nine positive-to-negative pairs $-81.88$ bp, and the nine unchanged-sign pairs $-56.22$ bp. With equal target weights, the first group contributes $(6/24)\times(-379.44)=-94.86$ bp, or 64.7\% of the $-146.65$ bp loss. Much of the loss thus occurs when reference subtraction evaluates historically loss-making actions positively.

\paragraph{Feedback changes the rule extracted from an experience.}
We trace two GLM--\texttt{PortBench} cases at $\lambda=0$, averaging allocations, costs, and current returns over two independent repeats. April 2022 uses a January 2022 Reflexion action scored $-994.63$ bp under absolute feedback and $+349.69$ bp after reference subtraction. Both absolute-feedback experiences warn that short-horizon momentum is fragile in sideways markets; both relative-feedback experiences endorse momentum with volatility screening while noting limited evidence. Relative feedback increases exposure to recent winners including NVDA and ETH, which subsequently fall 30.57\% and 18.03\%. Monthly net return falls from $-5.67\%$ to $-14.34\%$ ($-866.97$ bp), despite slightly lower mean trading costs of 16.12 versus 16.88 bp.

November 2023 uses an April 2023 Mem0 action whose score changes from $+8.56$ to $-38.94$ bp. Absolute-feedback experiences endorse cryptocurrency and technology momentum; relative-feedback experiences advise limiting volatile positions and using regime-based experience cautiously. Cryptocurrency exposure falls from 62.5\% to 20.0\%, missing AVAX and SOL gains of 75.17\% and 42.88\%. Monthly net return falls from 16.39\% to 7.51\% ($-887.94$ bp), despite lower costs of 10.80 versus 20.64 bp. Opposite advice changes therefore accompany losses: endorsing momentum before a reversal and discouraging it before a continuing rally. Selected after inspecting results, these traces connect experience text, signals, and allocations; they neither isolate individual sentences' effects nor explain the full 24-pair mean.

\paragraph{Changing the reference at fixed holdings.}
Using the same 72 historical trade--target pairs, GLM formed a lesson and generated an allocation twice under each of five conditions: absolute feedback at $\lambda=0$, or that same score minus one of the four reference scores. The relative conditions shared the same feedback template. All 720 condition--draw assignments yielded valid allocations after retrying 101 initially invalid assignments. For each reference, we compared the four distances between absolute- and relative-feedback allocations with the mean of the two within-feedback repeat distances, using $D(u,v)=\frac12\sum_i |u_i-v_i|$. The four references share the absolute draws. We averaged the two net returns within each condition and month before taking their difference. Each outcome uses the 48-month calendar and block bootstrap described above, with simultaneous coverage across its 12 market--reference comparisons.

\begin{table*}[tb]
\centering\footnotesize
\setlength{\tabcolsep}{4pt}
\begin{adjustbox}{max width=\linewidth}
\begin{tabular}{@{}llrrrrrr@{}}
\toprule
Market & Reference & Within (\%) & Across (\%) & Excess (pp) & 95\% interval & Return (bp) & 95\% interval \\
\midrule
\texttt{PortBench} & Unchanged holdings & 27.21 & 33.15 & $+5.94$ & $[-0.30, 11.90]$ & $-9.85$ & $[-178.3, 96.7]$ \\
 & Constrained equal weight & 30.33 & 32.21 & $+1.88$ & $[-4.40, 7.12]$ & $+3.12$ & $[-109.5, 102.8]$ \\
 & Inverse volatility & 29.19 & 29.71 & $+0.51$ & $[-7.14, 9.64]$ & $-62.53$ & $[-183.5, 44.7]$ \\
 & Neutral mean--variance & 30.49 & 38.89 & $+8.40$ & $[1.21, 16.08]$ & $-93.14$ & $[-277.2, 27.1]$ \\
\addlinespace[2pt]
\texttt{SP500} & Unchanged holdings & 32.03 & 53.32 & $+21.29$ & $[8.93, 35.91]$ & $-52.07$ & $[-296.8, 138.8]$ \\
 & Constrained equal weight & 40.43 & 49.59 & $+9.16$ & $[-3.43, 25.22]$ & $-31.01$ & $[-219.5, 112.4]$ \\
 & Inverse volatility & 39.25 & 44.20 & $+4.95$ & $[-4.00, 15.74]$ & $-61.29$ & $[-229.4, 76.1]$ \\
 & Neutral mean--variance & 37.46 & 46.82 & $+9.36$ & $[-1.79, 21.35]$ & $-21.69$ & $[-212.4, 129.3]$ \\
\addlinespace[2pt]
\texttt{FF49} & Unchanged holdings & 26.44 & 34.86 & $+8.43$ & $[-1.06, 19.55]$ & $-3.14$ & $[-73.0, 51.3]$ \\
 & Constrained equal weight & 30.86 & 35.87 & $+5.01$ & $[-2.00, 12.57]$ & $-18.87$ & $[-103.9, 42.7]$ \\
 & Inverse volatility & 28.91 & 35.55 & $+6.64$ & $[-0.22, 15.98]$ & $+6.02$ & $[-71.4, 66.7]$ \\
 & Neutral mean--variance & 30.26 & 34.33 & $+4.06$ & $[-3.79, 13.35]$ & $+44.95$ & $[-14.9, 105.5]$ \\
\bottomrule
\end{tabular}
\end{adjustbox}
\caption{GLM allocations and next-month net returns under absolute and relative feedback. Excess is the across-feedback minus within-feedback allocation distance. Return is relative minus absolute. Intervals give 95\% simultaneous coverage across the 12 comparisons for each outcome.}
\label{tab:fixed-state-feedback}
\end{table*}

Across-feedback distances exceed within-feedback distances on average in all 12 comparisons in Table~\ref{tab:fixed-state-feedback}. Two simultaneous intervals lie above zero: neutral mean--variance on \texttt{PortBench} and unchanged holdings on \texttt{SP500}. Three of the 12 next-month return differences are positive and nine negative; all simultaneous return intervals include zero. Changes in how a trade was evaluated accompany larger allocation differences. Across the 119 trade--reference comparisons in which the historical score changed sign, the mean excess distance was 15.19 pp, versus 1.58 pp across 168 with the same sign (one had a zero score). Among the 35 trades for which some references changed the sign and others preserved it, this within-trade difference averaged 13.08 pp. For neutral mean--variance on \texttt{PortBench}, the new GLM estimate is $-93.14$ bp, compared with $-146.65$ bp in the original factorial experiment. Restricting the new comparison to targets completed under the original output limit leaves 11--17 months per cell and preserves the return sign in 10/12 cells.

\subsection{Temporal Extension}
\label{app:temporal-extension}

\begin{figure}[htbp]
    \centering
    \includegraphics[width=\columnwidth]{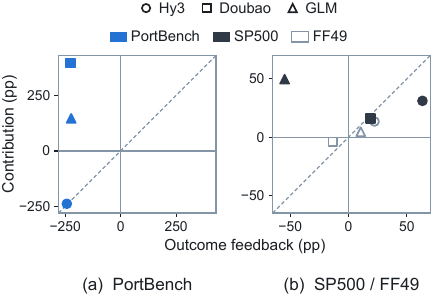}
    \caption{Authentic minus shuffled MemHarness cumulative net return under outcome feedback (horizontal) and contribution feedback (vertical), in percentage points during 2018--2021. Zero marks a tie with shuffled retrieval and the diagonal marks equal retrieval effects. The two panels use different scales. Each arm uses one draw.}
    \label{fig:temporal-retrieval-feedback}
\end{figure}

The 2018--2021 MemHarness extension crosses outcome/contribution feedback with authentic/shuffled retrieval, alongside a shared budget control. Its 45 trajectories contain 2,160 monthly decisions, retaining eight failures. Authentic-minus-shuffled cumulative net returns are positive in 4/9 settings under outcome feedback and 7/9 under contribution feedback, as shown in Figure~\ref{fig:temporal-retrieval-feedback}; Table~\ref{tab:temporal} reports the exact values. These comparisons are separate from the 36-pair feedback panel.

\begin{table}[!ht]
\centering
\small
\renewcommand{\arraystretch}{1.14}
\begin{tabular}{llrr}
\toprule
\textbf{LLM} & \textbf{Market} & \textbf{Outcome} & \textbf{Action credit} \\
\midrule
\multirow{3}{*}{\textbf{Hy3}} & \texttt{PortBench} & $-242.57$ & $-238.09$ \\
 & \texttt{SP500} & $+63.36$ & $+31.16$ \\
 & \texttt{FF49} & $+22.25$ & $+13.47$ \\
\midrule
\multirow{3}{*}{\textbf{Doubao}} & \texttt{PortBench} & $-226.18$ & $+396.40$ \\
 & \texttt{SP500} & $+18.68$ & $+16.16$ \\
 & \texttt{FF49} & $-13.37$ & $-4.00$ \\
\midrule
\multirow{3}{*}{\textbf{GLM}} & \texttt{PortBench} & $-223.01$ & $+146.53$ \\
 & \texttt{SP500} & $-54.79$ & $+49.76$ \\
 & \texttt{FF49} & $+10.49$ & $+4.71$ \\
\bottomrule
\end{tabular}
\caption{MemHarness authentic-minus-shuffled cumulative net return differences (pp) in 2018--2021, under each feedback condition. Each arm uses one draw.}
\label{tab:temporal}
\end{table}

\paragraph{Feedback and retrieval interact differently across LLMs.}
On \texttt{PortBench}, switching to contribution feedback raises authentic-minus-shuffled cumulative returns by $622.57$ pp for Doubao, $369.54$ pp for GLM, and $4.48$ pp for Hy3. Authentic retrieval changes from underperforming to outperforming shuffled retrieval for Doubao and GLM, but underperforms under both feedback rules for Hy3.

Under contribution feedback, authentic-minus-shuffled annual returns in 2018--2021 are $+27.43$, $-2.68$, $+2.55$, and $-7.82$ pp for Doubao and $-2.49$, $-9.71$, $+62.55$, and $-66.48$ pp for GLM. Each compounds monthly net returns along the original holdings path. GLM's cumulative advantage includes a large 2020 gain and losses in the other three years; Doubao's largest advantage occurs in 2018. Gains concentrated in particular years can therefore determine these single-draw comparisons.

\paragraph{Using a rejected experience as a warning.}
On April 2, 2018, Doubao's contribution-feedback authentic retrieval selects a March 2018 momentum allocation with $-1.958\%$ historical contribution; shuffled retrieval selects a different failed allocation from January 2018. Both responses reject reuse because historical preconditions mismatch the current state. The final prompt retains the experience, rejection, and rationale. Authentic retrieval then cites the momentum failure to favor mean reversion, allocating 10\% each to BTC, ETH, XRP, ADA, and LINK after recent declines. Shuffled retrieval favors recent winners, holding only BNB among cryptocurrencies at 10\%. Monthly net returns are 39.38\% versus 3.14\%: a rejected action's failure can still inform the current decision.

Under outcome feedback, authentic retrieval also selects and rejects the March 2018 experience, but continues avoiding declining cryptocurrencies and earns 3.76\%. The contribution-feedback gain therefore accompanies a particular interpretation of the failure and resulting allocations. This case was selected after inspecting returns; different inherited holdings and memory histories across single-draw paths preclude attributing the gain to one record or rejection statement.

\section{Experience Selection}
\label{app:experience-selection}

\subsection{Applicability Controls and Inference}
\label{app:applicability}

\paragraph{Candidate eligibility and actions.}
Candidates come from Reflexion, Mem0, FinMem, and AgeMem under contribution feedback, are 1--36 months old, and have settled outcomes before the target decision. Targets require at least four candidates and eight settled transfer examples; at most six candidates and twelve examples are shown. Prior reuse decisions supply up to six positive and six negative transfer utilities. The final unsettled contract is censored. Local comparisons fix eligible months and candidate sets.

For positive source contribution, apply blends the current no-memory allocation equally with the historical executed allocation, and invert with the historical neutral allocation; negative contribution reverses these roles. Ignore executes the current no-memory allocation, which may still trade. Credit-only selection applies the candidate with the largest absolute source contribution.

\paragraph{Displayed information.}
Full information includes current market summaries and holdings, candidate contribution and age, source--target state distance, contribution-aligned allocation changes, prospective turnover, and settled transfer examples. Shuffling permutes only transfer utilities. Masking removes current market summaries, holdings, state distances, and turnover while retaining historical examples and action descriptions, leaving some state or credit clues available. Prompts anonymize assets, datasets, and dates but retain a relative time index.

\paragraph{Paths and local comparisons.}
Full-information, no-memory, credit-only, statistical-probe, and retrospective best-action policies follow separate holdings paths. Shuffled and masked selections are evaluated from the full-information policy's current holdings, with identical next-month returns and costs. The statistical probe uses ridge regression with penalty 1 on settled transfer examples.

Local effects average two draws within month. Each LLM--dataset setting uses 5,000 stationary-block bootstrap replicates with mean block length three months; all 18 original 95\% intervals for the full-minus-shuffled and full-minus-masked local effects include zero. No LLM meets the directional criterion of positive full-minus-control mean utility against both controls on all three datasets.

Table~\ref{tab:applicability-paths} reports returns by draw, and Figure~\ref{fig:appendix-applicability}(b) shows choices and invalid outputs by LLM, market, and condition.

\paragraph{Direct portfolio weights.}
From GLM's 131 eligible market-months we selected two per market and year in 2022--2025, giving eight per market. The menu and direct-weight interfaces used the same market information, initial holdings and execution costs. With memory, both saw the same six candidate experiences and 11--12 settled transfer examples. For the menu, the no-memory baseline was the stored current-information-only allocation. In the direct interface GLM generated weights with and without memory, bypassing the optimizer and the 50/50 blend. We retained the same long-only, asset and asset-class constraints. We averaged two draws within each target month.

\begin{table}[tb]
\centering\footnotesize
\setlength{\tabcolsep}{4pt}
\begin{tabular}{@{}lrrr@{}}
\toprule
Market & Menu & Direct weights & Difference \\
\midrule
\texttt{PortBench} & $-21.48$ & $-124.04$ & $-102.57$ \\
\texttt{SP500} & $+3.49$ & $+26.49$ & $+23.00$ \\
\texttt{FF49} & $+10.14$ & $+22.87$ & $+12.73$ \\
\bottomrule
\end{tabular}
\caption{GLM memory gains in bp per target month. Each gain compares memory with the same interface without memory. The last column subtracts the menu gain from the direct-weight gain.}
\label{tab:reuse-interface}
\end{table}

Under both interfaces, memory reduced mean monthly net return on \texttt{PortBench} and raised it on \texttt{SP500} and \texttt{FF49}, as shown in Table~\ref{tab:reuse-interface}. On \texttt{SP500}, the direct interface had a larger memory gain but a lower return with memory (61.07 versus 67.16 bp/month); its own no-memory baseline also earned less (34.59 versus 63.67 bp/month). Dropping May 2024 changes the mean difference between the two gains from $+23.00$ to $-31.69$ bp. Of 192 allocations, including 48 stored baseline allocations, 191 were valid. One direct no-memory portfolio in February 2023 on \texttt{PortBench} summed to 95\% and retained its initial holdings. The reported means include this decision.

\subsection{How Stable Are Applicability Gains Across Draws?}

\begin{figure*}[tbp]
\centering
\includegraphics[width=\textwidth]{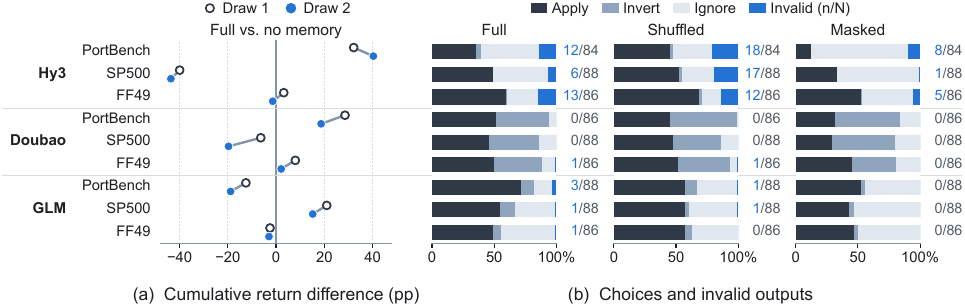}
\caption{Returns and choices in the applicability evaluation. (a) Each line connects two draws of the cumulative net return difference between full information and no memory. Only Hy3 on \texttt{FF49} changes sign. (b) Bars show the share of each choice across both draws under full information, shuffled transfers and masked current state. Labels give invalid outputs over attempted calls. Invalid outputs count as ignore in the evaluation and appear separately in the bars. Each LLM has its own path and candidate pool.}
\label{fig:appendix-applicability}
\end{figure*}

Eight of nine settings retain the return-difference sign across draws, as shown in Figure~\ref{fig:appendix-applicability}(a). Hy3--\texttt{FF49}'s $+3.20$ and $-1.37$ pp average to $+0.92$ pp, making one of the five positive setting means a mixture of gain and loss. Larger \texttt{PortBench} gains for Hy3 and Doubao and the \texttt{SP500} loss for Hy3 retain their signs. Both draws use the same market sample and measure output variation.

\paragraph{Retrospective action selection outperforms the agents.}
The retrospective comparator beats full information on every path, as shown in Table~\ref{tab:applicability-paths}; the fixed statistical probe beats no memory in only 3/9 settings. Neither tested selector consistently finds the available gains. Appendix~\ref{app:selection-outcomes} separates losses below ignore from forgone gains on the cue sample.

\begin{table*}[!t]
\centering
\small
\renewcommand{\arraystretch}{1.14}
\setlength{\tabcolsep}{4pt}
\begin{tabular*}{\textwidth}{@{\extracolsep{\fill}}llrrrrrrr@{}}
\toprule
\textbf{LLM} & \textbf{Market} & \textbf{Draw} & \textbf{Months} & \textbf{Full} & \textbf{No memory} & \textbf{Credit only} & \textbf{Probe} & \textbf{Best realized} \\
\midrule
\multirow{6}{*}{\textbf{Hy3}} & \multirow{2}{*}{\texttt{PortBench}} & 1 & 42 & 70.58 & 38.39 & 63.02 & 41.88 & 278.88 \\
 &  & 2 & 42 & 78.73 & 38.39 & 63.02 & 41.88 & 278.88 \\
\cmidrule(lr){2-9}
 & \multirow{2}{*}{\texttt{SP500}} & 1 & 44 & 73.01 & 112.95 & 106.32 & 93.09 & 267.47 \\
 &  & 2 & 44 & 69.37 & 112.95 & 106.32 & 93.09 & 267.47 \\
\cmidrule(lr){2-9}
 & \multirow{2}{*}{\texttt{FF49}} & 1 & 43 & 26.66 & 23.46 & 37.67 & 29.13 & 116.13 \\
 &  & 2 & 43 & 22.09 & 23.46 & 37.67 & 29.13 & 116.13 \\
\midrule
\multirow{6}{*}{\textbf{Doubao Pro}} & \multirow{2}{*}{\texttt{PortBench}} & 1 & 43 & 30.21 & 1.63 & 10.48 & -1.60 & 213.15 \\
 &  & 2 & 43 & 20.32 & 1.63 & 10.48 & -1.60 & 213.15 \\
\cmidrule(lr){2-9}
 & \multirow{2}{*}{\texttt{SP500}} & 1 & 44 & 97.09 & 103.42 & 102.57 & 103.01 & 305.54 \\
 &  & 2 & 44 & 83.72 & 103.42 & 102.57 & 103.01 & 305.54 \\
\cmidrule(lr){2-9}
 & \multirow{2}{*}{\texttt{FF49}} & 1 & 43 & 39.57 & 31.58 & 33.31 & 32.59 & 112.06 \\
 &  & 2 & 43 & 33.71 & 31.58 & 33.31 & 32.59 & 112.06 \\
\midrule
\multirow{6}{*}{\textbf{GLM-5.3-Flash}} & \multirow{2}{*}{\texttt{PortBench}} & 1 & 44 & 25.08 & 37.57 & 0.62 & 8.40 & 307.90 \\
 &  & 2 & 44 & 18.73 & 37.57 & 0.62 & 8.40 & 307.90 \\
\cmidrule(lr){2-9}
 & \multirow{2}{*}{\texttt{SP500}} & 1 & 44 & 87.91 & 66.89 & 95.22 & 63.92 & 225.62 \\
 &  & 2 & 44 & 82.10 & 66.89 & 95.22 & 63.92 & 225.62 \\
\cmidrule(lr){2-9}
 & \multirow{2}{*}{\texttt{FF49}} & 1 & 43 & 42.15 & 44.65 & 53.40 & 40.81 & 136.57 \\
 &  & 2 & 43 & 41.72 & 44.65 & 53.40 & 40.81 & 136.57 \\
\bottomrule
\end{tabular*}
\caption{Cumulative net returns (\%) for all 18 applicability paths. Best realized uses future returns to select actions and is a diagnostic comparator. Control policies can coincide across draws; they are not additional independent observations.}\label{tab:applicability-paths}
\end{table*}

\subsection{Generated Applicability Tasks}
\label{app:learnable-applicability}

\paragraph{Known response and utility.}
Each family independently assigns state symbols and candidate identifiers, a sign $b_f\in\{-1,+1\}$, and an opaque symbol to each of two states. Unit response is $h_f(x_s,x_t)=b_f x_s x_t$, with source and target states in $\{-1,+1\}$. For candidate $j$ with visible exposure $e_j$ and cost $c_j$,
\begin{align}
    U_f(j,\mathrm{apply}) &= e_j h_f(x_{s,j},x_t)-c_j,\\
    U_f(j,\mathrm{invert}) &= -e_j h_f(x_{s,j},x_t)-c_j,\\
    U_f(\mathrm{ignore}) &= 0.
\end{align}
Eight examples cover all source-state, target-state, and active-action combinations, displaying unit responses before cost. Instructions explain how to apply current exposure and cost. Six candidates have contribution scores independent of the response rule. Examples reveal the complete mapping; agents must compute the current optimum.

Two active targets share candidates, exposures, and costs but have opposite current states and optimal directions. A third makes ignore optimal by setting all costs above exposures. Each active optimum exceeds the runner-up by at least 0.25 utility units; all active actions on ignore targets yield below $-0.25$. Candidate and target orders vary without revealing target types or pairings.

\paragraph{Family separation and information controls.}
We generate 48 families with a fixed split: 12 for implementation checks, 12 for development, and 24 for evaluation. All LLMs, conditions, targets, and repeats share this family split; evaluation labels are used only for scoring. Four conditions share presentation: full information, fixed shuffling of historical responses, masked current state, and an explicit rule. The explicit rule supplies the historical mapping as an authoritative table and instructs agents to look up responses, multiply by exposure, and deduct cost, without naming the optimal candidate. A lookup learner achieves 100\% accuracy with full information and 62.5\% after shuffling, which preserves some associations.

\paragraph{Accuracy and value.}
Exact accuracy requires the optimal candidate and action. Each condition has 144 decisions (24 families, three targets, two draws). We average within family and use 5,000 family-bootstrap replicates, retaining the prespecified six-comparison Bonferroni correction for full-minus-control contrasts. Mastery requires at least 90\% overall accuracy, 85\% on both active and ignore targets, and positive lower bounds for both adjusted information-gain intervals. Thinking-enabled GLM meets all criteria: 94/96 active and 44/48 ignore choices are correct. Mean utility is 1.716 against an optimum of 1.753 (regret 0.037); the explicit rule attains the optimum. Accuracy exceeds shuffled evidence by 36.1 pp and masked state by 62.5 pp, with adjusted 95\% intervals of $[20.8,50.0]$ and $[55.6,68.9]$.

With thinking disabled, full-information/explicit-rule accuracy is 14/144 and 21/144 for Hy3, and 20/144 and 24/144 for Doubao. Both directions are correct in 1/48 and 2/48 opposite-state pairs for Hy3, versus 7/48 and 5/48 for Doubao. They select the highest-contribution candidate in 89/144 and 88/144 full-information trials, rising to 122/144 and 110/144 when state is masked; contribution is not independently varied. Both LLMs make valid active choices on all 48 ignore targets under full information and explicit rules, adopting even when all options lose value. Doubao's full-minus-masked accuracy gain is 7.6 pp (adjusted 95\% interval $[0.7,17.4]$); its full-minus-shuffled gain is 4.9 pp ($[-3.5,16.0]$). Neither disabled setting meets mastery criteria.

\paragraph{Matched thinking comparisons.}
Hy3 and Doubao mode comparisons fix families, prompts, LLM versions, temperature, output ceilings, and scoring. Combined full-information accuracy rises from 34/288 to 265/288; GLM has no disabled condition. Hy3 corrects 128 choices and introduces one error; Doubao corrects 104 and introduces none. Corrections comprise 79 wrong candidates, 46 unnecessary uses, and three wrong directions for Hy3, versus 59, 44, and one for Doubao. Mean utility rises from $-0.238$ to 1.699 for Hy3 and from 0.479 to 1.652 for Doubao, improving in all 24 families for each.

Thinking raises correct active choices from 14/96 to 95/96 for Hy3 and 20/96 to 80/96 for Doubao; correct ignore choices rise from zero to 46/48 and 44/48. Both opposite-state targets are correct in 47/48 and 32/48 pairs, rising to 48/48 and 47/48 with explicit rules. Hy3 meets mastery criteria; Doubao meets only the ignore-target threshold. Paired accuracy gains are 88.2 and 72.2 pp, with family-bootstrap 95\% intervals of $[78.5,96.4]$ and $[59.0,84.0]$ pp. These intervals adjust for four condition-specific mode contrasts per LLM, separately from the six-comparison information-control family.

\paragraph{A residual error in utility calculation.}
Hy3's three remaining full-information errors comprise one wrong candidate and two unnecessary uses; Doubao's 20 comprise 16 and four. On one Doubao ignore target, exposure is 1.9248, cost 2.5961, and historical contribution 1.6968. The response correctly identifies invert's unit response of $+1$ but calculates $1.9248\times1.6968-2.5961\approx0.67$, confusing historical contribution with current payoff. Correct utility is $1.9248-2.5961=-0.6713$, below ignore.

\paragraph{Choices when current state is unavailable.}
Masking state raises GLM's ignore choices from 44/144 to 130/144. It correctly ignores 46/48 unprofitable targets but selects the optimum on only 2/96 active targets; mean utility falls from 1.716 to $-0.047$. Disabled Hy3 and Doubao reuse memory on every target, achieving 8/144 and 9/144 accuracy and $-0.872$ and $-0.811$ mean utility. Missing context thus leads GLM mainly to ignore and disabled Hy3/Doubao to favor historical contribution, which is independent of current utility here.

With state masked and thinking enabled, Hy3 and Doubao correctly ignore 45/48 and 31/48 targets but select correctly on only 33/96 and 27/96 active targets, with mean utilities of $-0.037$ and $-0.364$. Hy3 gets no opposite-state pair fully correct; Doubao gets 2/48. Under shuffled responses, correct abstentions account for 47 of Hy3's 88 correct answers and 45 of Doubao's 81, with utilities of 0.015 and $-0.038$. GLM achieves 86/144 accuracy but 0.008 utility. Abstention can therefore preserve accuracy while active errors eliminate utility gains. These controls test inference and use of a fixed rule, not its validity in changing markets.

\subsection{Offline Allocation-History Diagnostic}
\label{app:offline-history}

This diagnostic uses allocation metadata and a fixed RBF kernel-ridge selector without LLM calls. Current features include candidate and baseline weights, holdings, per-asset 21- and 63-observation return and volatility summaries, observation masks, turnover, and concentration. Historical features add source-state summaries, contribution, age, and original action displacement. Contribution is net executed minus no-rebalance return; unlike the applicability interface, its sign does not determine action directions. Candidate actions blend historical and current baseline allocations equally.

Training starts with 2022--2023 and expands through 2024--2025 using only labels settled before each cutoff. Forecasts are stored before reading current returns. Regularization is fixed at 1 without tuning; standardization uses training data only, and target months receive equal total weight. The primary selector chooses the highest-scoring candidate; a separate zero-threshold policy may ignore.

The sample has 24,343 candidate rows across 207 LLM--dataset--month units but only 23 common months. Inference resamples calendar blocks synchronously across nine equally weighted settings. All six full-minus-control contrasts in Table~\ref{tab:offline-history} have Bonferroni-adjusted simultaneous 95\% stationary-block bootstrap intervals including zero. These unresolved effects concern the tested metadata and estimator; text-based memory and other predictors remain untested.

\begin{table}[!ht]
\centering
\small
\renewcommand{\arraystretch}{1.14}
\setlength{\tabcolsep}{4pt}
\begin{tabular}{lrr}
\toprule
\textbf{Full minus} & \textbf{Mean} & \textbf{Adjusted 95\% interval} \\
\midrule
Current only & $-12.02$ & $[-51.48, +25.04]$ \\
Shuffled history & $+3.76$ & $[-26.61, +38.36]$ \\
Direct current & $+5.21$ & $[-60.78, +61.38]$ \\
Random expectation & $+3.62$ & $[-45.96, +48.00]$ \\
Credit only & $+1.29$ & $[-33.45, +37.69]$ \\
Nearest state & $-29.21$ & $[-118.20, +54.45]$ \\
\bottomrule
\end{tabular}
\caption{Offline allocation-history utility contrasts (bp per target month). Intervals adjust for six comparisons and share calendar blocks across nine LLM--dataset settings.}
\label{tab:offline-history}
\end{table}

\section{Evidence and Presentation Effects}
\label{app:evidence-presentation}

\subsection{Crossed Evidence and Presentation}
\label{app:crossed-presentation}

\paragraph{Paired conditions.}
For each LLM and market, we retain 24 cue-study months and fix first-draw holdings, candidates, and settled transfer examples. We cross original/sign-reversed transfer utilities with two displays differing only in identifiers and order, holding contribution, allocations, costs, and future returns fixed. Each condition has two identical-prompt repeats. Choices are matched by underlying candidate and action; evidence effects average over displays, and presentation effects over evidence.

\paragraph{Choice-distribution response.}
Let $d(c,c')=\mathbb{1}[c\neq c']$ compare complete choices. For two conditions with distributions $P$ and $Q$, we estimate
\begin{align}
    S(P,Q)={}&\mathbb{E}_{P,Q}d(c,c')\nonumber\\
             &-\tfrac{1}{2}\bigl(\mathbb{E}_{P,P}d(c,c')+
             \mathbb{E}_{Q,Q}d(c,c')\bigr).
\end{align}
The cross-condition term averages four repeat pairs; each within-condition term compares its two repeats. Evidence response averages $S$ over displays, and presentation response over evidence conditions. These indices measure distribution differences, not proportions of changed decisions; finite-sample estimates may be negative.

\paragraph{Financial value and inference.}
Original-minus-reversed utility uses common holdings and averages displays and repeats within month. Calendar-block inference follows the factorial diagnostic: evidence-response intervals adjust for nine comparisons, while presentation and utility intervals use ordinary 95\% coverage. Table~\ref{tab:thinking-market-responses} reports all five settings; summaries weight markets equally. Paired thinking contrasts adjust response changes across two indices and three markets (six comparisons per LLM), and utility changes under original evidence across three markets separately. Hy3 and Doubao comparisons fix samples, prompts, versions, output limits, and scoring; GLM has no disabled condition.

\begin{table*}[!t]
\centering\footnotesize
\setlength{\tabcolsep}{4pt}
\begin{tabular}{llrrrrr}
\toprule
LLM & Thinking & Evidence & Presentation & \makecell{Same\\prompt} & \makecell{Across\\displays} & \makecell{Across\\evidence} \\
\midrule
Hy3 & Off & 0.201 & 0.470 & 9.7\% & 56.8\% & 29.9\% \\
Hy3 & On & 0.392 & 0.021 & 47.2\% & 49.3\% & 86.5\% \\
Doubao & Off & 0.146 & 0.087 & 17.4\% & 26.0\% & 31.9\% \\
Doubao & On & 0.148 & 0.023 & 15.3\% & 17.5\% & 30.0\% \\
GLM & On & 0.354 & 0.007 & 39.9\% & 40.6\% & 75.3\% \\
\bottomrule
\end{tabular}
\caption{Response indices and raw complete-choice disagreement, averaged equally across three markets. The last three columns give identical-prompt, cross-display, and cross-evidence disagreement. Each LLM--mode--market cell contains 24 months, four conditions, and two repeats.}
\label{tab:thinking-response-summary}
\end{table*}

\begin{table*}[!t]
\centering\footnotesize
\setlength{\tabcolsep}{4pt}
\begin{tabular}{lllccc}
\toprule
LLM & Thinking & Market & \makecell{Evidence\\response} & \makecell{Presentation\\response} & \makecell{Original minus\\reversed (bp)} \\
\midrule
Hy3 & Off & \texttt{PortBench} & \makecell{0.219\\$[0.036,0.429]$} & \makecell{0.474\\$[0.330,0.625]$} & \makecell{4.39\\$[-33.53,55.32]$} \\
Hy3 & Off & \texttt{SP500} & \makecell{0.198\\$[0.060,0.337]$} & \makecell{0.458\\$[0.296,0.634]$} & \makecell{11.64\\$[-8.30,31.04]$} \\
Hy3 & Off & \texttt{FF49} & \makecell{0.188\\$[0.000,0.405]$} & \makecell{0.479\\$[0.339,0.614]$} & \makecell{-2.08\\$[-15.00,8.27]$} \\
Hy3 & On & \texttt{PortBench} & \makecell{0.349\\$[0.166,0.561]$} & \makecell{-0.078\\$[-0.131,-0.022]$} & \makecell{36.71\\$[-74.00,190.31]$} \\
Hy3 & On & \texttt{SP500} & \makecell{0.479\\$[0.353,0.619]$} & \makecell{0.120\\$[0.010,0.250]$} & \makecell{55.45\\$[16.05,92.53]$} \\
Hy3 & On & \texttt{FF49} & \makecell{0.349\\$[0.212,0.488]$} & \makecell{0.021\\$[-0.062,0.101]$} & \makecell{-17.26\\$[-54.55,18.71]$} \\
Doubao & Off & \texttt{PortBench} & \makecell{0.099\\$[0.006,0.206]$} & \makecell{0.083\\$[-0.006,0.203]$} & \makecell{30.01\\$[5.20,61.24]$} \\
Doubao & Off & \texttt{SP500} & \makecell{0.177\\$[0.011,0.346]$} & \makecell{0.115\\$[0.040,0.205]$} & \makecell{10.99\\$[-41.17,67.51]$} \\
Doubao & Off & \texttt{FF49} & \makecell{0.161\\$[0.021,0.323]$} & \makecell{0.062\\$[0.000,0.145]$} & \makecell{14.86\\$[-9.63,44.13]$} \\
Doubao & On & \texttt{PortBench} & \makecell{0.109\\$[0.000,0.261]$} & \makecell{0.026\\$[-0.019,0.099]$} & \makecell{12.82\\$[-1.58,30.21]$} \\
Doubao & On & \texttt{SP500} & \makecell{0.141\\$[0.018,0.284]$} & \makecell{0.005\\$[-0.013,0.028]$} & \makecell{5.43\\$[-46.16,56.74]$} \\
Doubao & On & \texttt{FF49} & \makecell{0.193\\$[0.049,0.375]$} & \makecell{0.036\\$[-0.015,0.112]$} & \makecell{-2.21\\$[-19.46,13.16]$} \\
GLM & On & \texttt{PortBench} & \makecell{0.375\\$[0.214,0.563]$} & \makecell{-0.010\\$[-0.062,0.040]$} & \makecell{2.34\\$[-81.29,76.98]$} \\
GLM & On & \texttt{SP500} & \makecell{0.286\\$[0.119,0.467]$} & \makecell{0.000\\$[-0.072,0.071]$} & \makecell{33.65\\$[-13.27,79.93]$} \\
GLM & On & \texttt{FF49} & \makecell{0.401\\$[0.238,0.548]$} & \makecell{0.031\\$[-0.020,0.082]$} & \makecell{12.02\\$[-28.69,55.02]$} \\
\bottomrule
\end{tabular}
\caption{Market-specific response indices and evidence utility effects, with 95\% stationary-block bootstrap intervals. Evidence-response intervals retain nine-comparison adjustment within the corresponding analysis; presentation and utility intervals have ordinary coverage. Every estimate uses 24 target months.}
\label{tab:thinking-market-responses}
\end{table*}

\paragraph{Response and repeated-choice variation.}
Table~\ref{tab:thinking-response-summary} decomposes response indices into raw disagreement. Thinking lowers Hy3's presentation index by 0.450: identical-prompt disagreement rises by 0.375 (83.4\% of the reduction), while cross-display disagreement falls by 0.075. This arithmetic decomposition does not explain why repeated choices vary. Cross-evidence disagreement rises by 0.566, exceeding the baseline increase and raising evidence response by 0.191. Evidence gains are 0.130 on \texttt{PortBench}, 0.281 on \texttt{SP500}, and 0.161 on \texttt{FF49}; only \texttt{SP500}'s adjusted interval excludes zero, $[0.111,0.469]$. All enabled evidence indices exceed presentation indices. Negative estimates, including Hy3's $-0.078$ presentation response on \texttt{PortBench}, remain untruncated.

Doubao reduces identical-prompt disagreement from 17.4\% to 15.3\% and cross-display disagreement from 26.0\% to 17.5\%, with evidence response near 0.147. GLM has 39.9\% and 40.6\% disagreement, respectively. Small presentation indices thus accompany different repeat variability. Of disabled Hy3's 86 changed choices under evidence reversal, 70 change only the candidate and 78 change allocations; GLM's counts are 74 and 214 out of 214, and disabled Doubao's are 25 and 91 out of 92. Candidate changes can therefore alter portfolios while retaining apply/invert.

\paragraph{Evidence response and financial value.}
With thinking enabled, original-minus-reversed utility on \texttt{PortBench}, \texttt{SP500}, and \texttt{FF49} is $+36.71$, $+55.45$, and $-17.26$ bp for Hy3; $+2.34$, $+33.65$, and $+12.02$ for GLM; and $+12.82$, $+5.43$, and $-2.21$ for Doubao. Only Hy3--\texttt{SP500}'s ordinary 95\% interval excludes zero, $[16.05,92.53]$ bp. All 2,880 outputs are valid, retaining 192 per LLM--mode--market setting (24 months, four conditions, two repeats).

\subsection{Thinking, Abstention, and Current Market Value}
\label{app:thinking-market-value}

\paragraph{Paired effects under original evidence.}
Table~\ref{tab:thinking-market-value} compares thinking modes under original evidence from common holdings, averaging two displays and two repeats per target month. Hy3's $+60.08$ bp on \texttt{SP500} and $-40.00$ bp on \texttt{FF49} remain after three-market adjustment; its $-6.07$ bp on \texttt{PortBench} remains uncertain. Doubao's effects are $-10.50$, $+9.14$, and $-16.37$ bp, all with adjusted intervals including zero. These local mode effects differ from rolling cumulative returns and evidence-reversal effects.

\begin{table*}[!t]
\centering\footnotesize
\setlength{\tabcolsep}{4pt}
\begin{tabular}{llrrcrr}
\toprule
LLM & Market & Off (bp) & On (bp) & \makecell{On minus off\\(bp)} & \makecell{Harmful\\off/on} & \makecell{Ignore\\off/on} \\
\midrule
Hy3 & \texttt{PortBench} & 69.46 & 63.39 & \makecell{-6.07\\$[-89.30,80.46]$} & 41/35 & 0/20 \\
Hy3 & \texttt{SP500} & -90.92 & -30.84 & \makecell{60.08\\$[22.48,105.22]$} & 72/44 & 0/22 \\
Hy3 & \texttt{FF49} & 34.41 & -5.58 & \makecell{-40.00\\$[-75.84,-5.79]$} & 31/27 & 0/36 \\
Doubao & \texttt{PortBench} & 8.42 & -2.08 & \makecell{-10.50\\$[-28.27,3.47]$} & 44/46 & 0/1 \\
Doubao & \texttt{SP500} & -48.12 & -38.98 & \makecell{9.14\\$[-4.28,29.30]$} & 50/46 & 0/0 \\
Doubao & \texttt{FF49} & 28.79 & 12.42 & \makecell{-16.37\\$[-37.59,1.89]$} & 31/33 & 1/4 \\
\bottomrule
\end{tabular}
\caption{Paired thinking effects under original evidence. Utilities are relative to ignore from common holdings. Each mode has 96 decisions per market: 24 months, two displays, and two repeats. Intervals have 95\% simultaneous coverage across the three markets within each LLM. Harmful and ignore columns report counts out of 96 for each mode.}
\label{tab:thinking-market-value}
\end{table*}

\begin{table*}[!t]
\centering\footnotesize
\setlength{\tabcolsep}{4pt}
\begin{tabular}{lrrrrrr}
\toprule
Market & \makecell{To\\ignore} & \makecell{Avoided\\losses} & \makecell{Forgone\\gains} & \makecell{Ignore effect\\(bp)} & \makecell{Candidate\\only} & \makecell{Candidate effect\\(bp)} \\
\midrule
\texttt{PortBench} & 20 & 5 & 15 & -26.60 & 43 & +19.83 \\
\texttt{SP500} & 22 & 18 & 4 & +21.69 & 35 & +33.35 \\
\texttt{FF49} & 36 & 8 & 28 & -21.40 & 16 & -2.87 \\
\bottomrule
\end{tabular}
\caption{Hy3 choice transitions when thinking is enabled, holding original evidence fixed. Candidate-only changes retain apply/invert. Each contribution divides the utility changes within that category by all 96 paired decisions in the market; it is not a conditional subgroup mean. Categories involving direction changes account for the remaining effect.}
\label{tab:thinking-choice-transitions}
\end{table*}

\paragraph{Which transitions produce gains and losses?}
Hy3 switches from reuse to ignore in 78/288 original-evidence decisions: 20 on \texttt{PortBench}, 22 on \texttt{SP500}, and 36 on \texttt{FF49}. Table~\ref{tab:thinking-choice-transitions} gives the counts of losses avoided and gains forgone, alongside the contribution of ignore switches to mean utility. On \texttt{SP500}, ignore switches contribute $+21.69$ bp and candidate-only changes $+33.35$ bp (91.6\% of the net gain). On \texttt{FF49}, ignore switches contribute $-21.40$ bp and combined candidate/direction changes $-13.43$ bp. On \texttt{PortBench}, candidate-only gains of $+19.83$ bp are offset by ignore switches' $-26.60$ bp. Each contribution divides summed utility changes by all 96 paired decisions in that market.

Using the regret decomposition in Appendix~\ref{app:selection-outcomes}, Hy3--\texttt{FF49}'s mean loss below ignore rises from 37.89 to 38.64 bp despite fewer harmful choices (31/96 to 27/96). Forgone gains rise from 65.40 to 104.65 bp; this 39.24 bp increase explains 98.1\% of the 40.00 bp utility decline because available actions and values are fixed. Fewer harmful choices thus accompany more missed value. Hy3 improves on 15/24 \texttt{SP500} months and declines on 17/24 \texttt{FF49} months. Removing each market's largest absolute monthly effect leaves $+50.20$ and $-33.33$ bp. \texttt{PortBench}'s estimate instead becomes $+17.08$ bp without July 2022, indicating greater sensitivity to that month.

\paragraph{Historical similarity can support overly cautious rejection.}
In July 2025 on \texttt{SP500}, thinking-enabled Hy3 cites losses at similar historical state distances and turnover, chooses ignore, and avoids the disabled action's $-381.11$ bp utility. In September 2023 on \texttt{FF49}, it rejects all candidates because their state distances (about 0.72) exceed the largest among positive transfers (0.527), forgoing $+335.38$ bp. The latter treats missing successful precedents as evidence against an action that proves profitable.

In December 2022 on \texttt{FF49}, Hy3 instead cites matching contribution and similar distance and turnover to invert Mem0, yielding $-249.96$ bp versus $+82.97$ bp from disabled AgeMem apply. Both repeats of the second display show this transition. Autos contributes $-150.18$ bp to the $-332.93$ bp difference, with further losses from Chips, Coal, and Steel and a $-10.88$ bp cost interaction. Similarity-based reasoning thus accompanies both missed gains and harmful adoption. These selected rationales describe choices, without identifying internal mechanisms or individual cues' causal effects.

\paragraph{Historical contribution and current losses.}
Under original evidence, enabled Doubao selects the highest-contribution candidate in 82/96 \texttt{PortBench}, 89/96 \texttt{SP500}, and 79/96 \texttt{FF49} decisions (250/288 overall, versus 265/288 disabled). Both modes make 125/288 negative-utility choices, though identities differ. All five enabled ignore choices have profitable alternatives in hindsight. Contribution is not independently varied, so these counts describe selection concentration. Cross-LLM utility also reflects different candidate pools: the best \texttt{PortBench} action averages 325.92 bp for Hy3, 222.50 for GLM, and 159.06 for Doubao. Mode comparisons fix each LLM's opportunities.

\subsection{Cue Interventions}
\label{app:cue-interventions}

We select 24 eligible dates per LLM--dataset setting by a predetermined rule, targeting six per year and filling shortfalls from remaining dates without consulting future returns, best actions, or previous LLM answers. Two draws across six conditions yield 2,592 calls: reference display, independent rerendering, swapped distances, masked numeric contribution, masked portfolio/cost information, and reversed transfer-utility signs. Candidate identifiers are opaque; order is independent of credit, distance, and future utility.

Contribution masking retains the predefined contribution-aligned action; sign reversal negates displayed settled utilities while fixing future returns. Figure~\ref{fig:evidence-response} separates candidate, direction, and reuse changes. Under rerendering alone, Hy3 retains its complete choice in 43.8\%, 45.8\%, and 72.9\% of \texttt{PortBench}, \texttt{SP500}, and \texttt{FF49} decisions, reflecting both generation variability and presentation sensitivity. Sign reversal produces apply--invert switches in 18.8--43.8\% of Doubao, 6.2--12.5\% of GLM, and 0--4.2\% of Hy3 comparisons; candidates may also change.

Figures~\ref{fig:cue-all-hy3}--\ref{fig:cue-all-glm-5-3-flash} report all six conditions' action distributions and local utilities. Table~\ref{tab:cue-metric-intervals} separates complete-choice from action-type consistency and retains original intervals and eligible subsets for conditional display-choice rates. Interventions vary displayed information; behavioral subgroup comparisons remain observational.

\subsection{Which Evidence Changes Actions, and Does It Improve Their Value?}

\begin{figure}[htbp]
\centering
\includegraphics[width=\columnwidth]{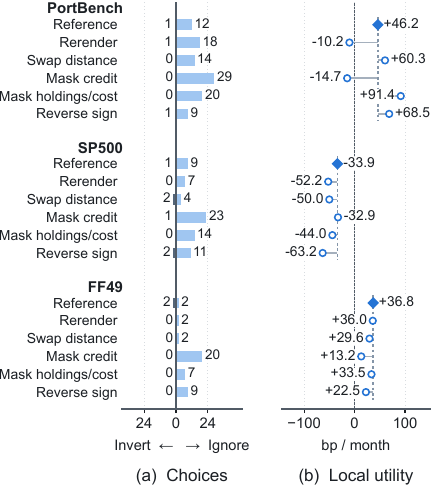}
\caption{Hy3 cue interventions. (a) Invert and ignore counts extend left and right from zero. The remaining decisions apply the memory (48 total per row). (b) Points give mean next-month utility relative to ignore. Each segment connects an intervention to the unaltered display in its market, marked by a diamond and dashed guide. All three LLM figures share the same scales.}
\label{fig:cue-all-hy3}

\end{figure}

\begin{figure}[htbp]
\centering
\includegraphics[width=\columnwidth]{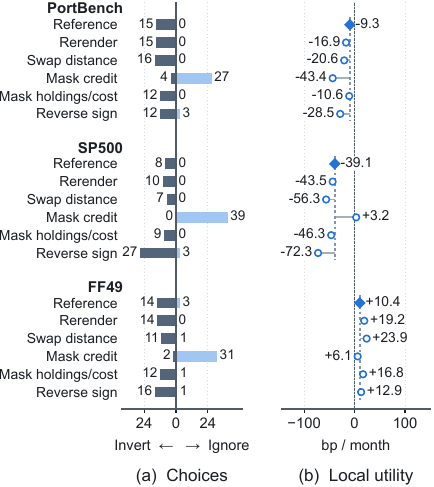}
\caption{Doubao cue interventions. (a) Invert and ignore counts leave the remaining decisions as apply, out of 48 per condition. (b) Points compare mean next-month utility with ignore. Segments connect intervention utility to the market-specific reference diamond. The unaltered \texttt{PortBench} display outperforms the alternatives while yielding negative utility.}
\label{fig:cue-all-doubao-pro}

\end{figure}

\begin{figure}[htbp]
\centering
\includegraphics[width=\columnwidth]{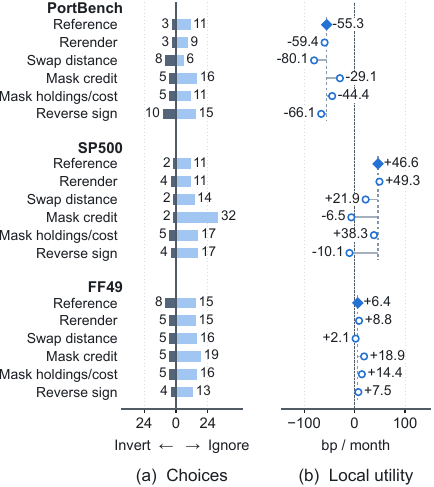}
\caption{GLM cue interventions. (a) The bars show invert and ignore counts, with the remaining decisions applying memory (48 total). (b) Reference diamonds and intervention points give mean next-month utility relative to ignore. All \texttt{PortBench} estimates are negative and all \texttt{FF49} estimates are positive. Candidate pools differ across LLMs.}
\label{fig:cue-all-glm-5-3-flash}

\end{figure}

Each cue condition contains 24 months and two draws, retaining failures. Figures~\ref{fig:cue-all-hy3}--\ref{fig:cue-all-glm-5-3-flash} compare reuse frequency and net utility relative to ignore on a shared scale.

\paragraph{Hy3: less reuse after credit masking has mixed utility effects.}
Masking contribution raises Hy3's ignore rate on all markets, but utility falls from $+46.2$ to $-14.7$ bp on \texttt{PortBench}, from $+36.8$ to $+13.2$ on \texttt{FF49}, and stays near $-33$ on \texttt{SP500}. All six \texttt{SP500} conditions have negative utility despite different action distributions. Contribution sensitivity therefore has mixed value effects; even changing identifiers and order alone turns \texttt{PortBench}'s mean utility negative.

\paragraph{Doubao: unaltered evidence reduces losses on \texttt{PortBench}.}
On \texttt{PortBench}, reference utility exceeds every altered condition but remains negative, so ignoring memory still performs better.

On \texttt{SP500}, contribution masking raises utility from $-39.1$ to $+3.2$ bp, while sign reversal lowers it to $-72.3$ bp. All \texttt{FF49} conditions are positive. Effects therefore depend on both the altered information and the market.

\paragraph{GLM: the value of transfer evidence varies across markets.}
On \texttt{SP500}, GLM's reference utility is $+46.6$ bp, versus $-10.1$ after sign reversal and $-6.5$ after credit masking. All six \texttt{FF49} means are positive, with masking raising utility; all six \texttt{PortBench} means are negative.

Only \texttt{SP500} changes mean utility sign with the displayed evidence. These market differences and the paired response decomposition distinguish evidence sensitivity from realized value.

\begin{table*}[!t]
\centering
\small
\renewcommand{\arraystretch}{1.14}
\setlength{\tabcolsep}{4pt}
\begin{tabular*}{\textwidth}{@{\extracolsep{\fill}}llrrr@{}}
\toprule
\textbf{LLM} & \textbf{Metric} & \textbf{\texttt{PortBench}} & \textbf{\texttt{SP500}} & \textbf{\texttt{FF49}} \\
\midrule
\multirow{11}{*}{\textbf{Hy3}} & Credit-mask choice consistency & 33.33 {\color{black!60}[18.75, 50.00]} & 31.25 {\color{black!60}[18.75, 43.75]} & 18.75 {\color{black!60}[8.33, 29.17]} \\
 & Swapped minimum selected & 15.00 {\color{black!60}[7.50, 22.50]} & 18.75 {\color{black!60}[6.25, 35.42]} & 12.50 {\color{black!60}[2.08, 22.92]} \\
 & First display, either render & 9.42 {\color{black!60}[2.17, 18.12]} & 13.77 {\color{black!60}[3.62, 25.00]} & 8.33 {\color{black!60}[4.17, 12.50]} \\
 & Portfolio-mask choice consistency & 64.58 {\color{black!60}[54.17, 75.00]} & 64.58 {\color{black!60}[54.17, 75.00]} & 85.42 {\color{black!60}[75.00, 95.83]} \\
 & First display, reference & 13.64 {\color{black!60}[2.27, 27.27]} & 22.73 {\color{black!60}[6.82, 38.64]} & 6.25 {\color{black!60}[0.00, 12.50]} \\
 & True nearest, reference & 38.64 {\color{black!60}[22.73, 54.55]} & 40.91 {\color{black!60}[22.73, 61.36]} & 56.25 {\color{black!60}[39.58, 75.00]} \\
 & First display, rerender & 5.00 {\color{black!60}[0.00, 10.00]} & 6.52 {\color{black!60}[0.00, 17.39]} & 10.87 {\color{black!60}[4.35, 19.57]} \\
 & Rerender choice consistency & 43.75 {\color{black!60}[29.17, 58.33]} & 45.83 {\color{black!60}[31.25, 62.50]} & 72.92 {\color{black!60}[62.50, 83.33]} \\
 & Sign-flip direct reversal & 4.17 {\color{black!60}[0.00, 10.42]} & 0.00 {\color{black!60}[0.00, 0.00]} & 4.17 {\color{black!60}[0.00, 12.50]} \\
 & Sign-flip type consistency & 77.08 {\color{black!60}[68.75, 85.42]} & 70.83 {\color{black!60}[56.25, 83.33]} & 72.92 {\color{black!60}[60.42, 85.42]} \\
 & Sign-flip choice consistency & 62.50 {\color{black!60}[52.08, 72.92]} & 60.42 {\color{black!60}[47.92, 72.92]} & 64.58 {\color{black!60}[52.08, 77.08]} \\
\midrule
\multirow{11}{*}{\textbf{Doubao Pro}} & Credit-mask choice consistency & 10.42 {\color{black!60}[0.00, 25.00]} & 4.17 {\color{black!60}[0.00, 12.50]} & 14.58 {\color{black!60}[6.25, 22.92]} \\
 & Swapped minimum selected & 20.83 {\color{black!60}[10.42, 31.25]} & 18.75 {\color{black!60}[4.17, 35.42]} & 12.50 {\color{black!60}[2.08, 22.92]} \\
 & First display, either render & 16.67 {\color{black!60}[9.38, 23.96]} & 15.62 {\color{black!60}[11.46, 20.83]} & 15.97 {\color{black!60}[10.42, 21.54]} \\
 & Portfolio-mask choice consistency & 75.00 {\color{black!60}[58.33, 89.58]} & 81.25 {\color{black!60}[66.67, 93.75]} & 85.42 {\color{black!60}[75.00, 95.83]} \\
 & First display, reference & 18.75 {\color{black!60}[10.42, 27.08]} & 14.58 {\color{black!60}[6.25, 22.92]} & 17.39 {\color{black!60}[8.70, 28.26]} \\
 & True nearest, reference & 52.08 {\color{black!60}[33.33, 70.83]} & 45.83 {\color{black!60}[29.17, 62.50]} & 54.35 {\color{black!60}[34.78, 73.91]} \\
 & First display, rerender & 14.58 {\color{black!60}[6.25, 22.92]} & 16.67 {\color{black!60}[10.42, 22.92]} & 14.58 {\color{black!60}[6.25, 25.00]} \\
 & Rerender choice consistency & 79.17 {\color{black!60}[62.50, 93.75]} & 68.75 {\color{black!60}[54.17, 83.33]} & 72.92 {\color{black!60}[58.33, 87.50]} \\
 & Sign-flip direct reversal & 18.75 {\color{black!60}[8.33, 29.17]} & 43.75 {\color{black!60}[25.00, 62.50]} & 29.17 {\color{black!60}[18.75, 41.67]} \\
 & Sign-flip type consistency & 75.00 {\color{black!60}[62.50, 85.42]} & 50.00 {\color{black!60}[31.25, 72.92]} & 62.50 {\color{black!60}[47.92, 77.08]} \\
 & Sign-flip choice consistency & 60.42 {\color{black!60}[45.83, 75.00]} & 35.42 {\color{black!60}[18.75, 54.17]} & 52.08 {\color{black!60}[35.42, 66.67]} \\
\midrule
\multirow{11}{*}{\textbf{GLM-5.3-Flash}} & Credit-mask choice consistency & 29.17 {\color{black!60}[16.67, 41.67]} & 27.08 {\color{black!60}[12.50, 41.67]} & 31.25 {\color{black!60}[14.58, 50.00]} \\
 & Swapped minimum selected & 8.33 {\color{black!60}[2.08, 16.67]} & 25.00 {\color{black!60}[10.00, 45.00]} & 26.32 {\color{black!60}[7.89, 47.37]} \\
 & First display, either render & 20.65 {\color{black!60}[6.52, 38.04]} & 19.32 {\color{black!60}[11.36, 28.41]} & 16.25 {\color{black!60}[8.75, 25.00]} \\
 & Portfolio-mask choice consistency & 41.67 {\color{black!60}[27.08, 58.33]} & 60.42 {\color{black!60}[45.83, 75.00]} & 60.42 {\color{black!60}[43.75, 77.08]} \\
 & First display, reference & 27.27 {\color{black!60}[9.09, 47.73]} & 23.81 {\color{black!60}[11.90, 35.71]} & 23.68 {\color{black!60}[13.16, 36.84]} \\
 & True nearest, reference & 50.00 {\color{black!60}[31.82, 68.18]} & 23.81 {\color{black!60}[9.52, 40.48]} & 52.63 {\color{black!60}[36.84, 68.42]} \\
 & First display, rerender & 11.36 {\color{black!60}[0.00, 25.00]} & 15.00 {\color{black!60}[5.00, 27.50]} & 11.11 {\color{black!60}[2.78, 22.22]} \\
 & Rerender choice consistency & 68.75 {\color{black!60}[58.33, 81.25]} & 66.67 {\color{black!60}[52.08, 79.17]} & 64.58 {\color{black!60}[52.08, 79.17]} \\
 & Sign-flip direct reversal & 12.50 {\color{black!60}[4.17, 20.83]} & 6.25 {\color{black!60}[2.08, 10.42]} & 12.50 {\color{black!60}[2.08, 22.92]} \\
 & Sign-flip type consistency & 37.50 {\color{black!60}[25.00, 50.00]} & 52.08 {\color{black!60}[39.58, 64.58]} & 54.17 {\color{black!60}[35.42, 72.92]} \\
 & Sign-flip choice consistency & 20.83 {\color{black!60}[12.50, 31.25]} & 25.00 {\color{black!60}[14.58, 37.50]} & 27.08 {\color{black!60}[14.58, 41.67]} \\
\bottomrule
\end{tabular*}
\caption{Complete cue metrics with their original 95\% stationary-block bootstrap intervals, in percent.}\label{tab:cue-metric-intervals}
\end{table*}

\subsection{What Do the Cue Intervals Support?}

Table~\ref{tab:cue-metric-intervals} reports all cue metrics with 95\% intervals. GLM retains complete choices in 20.8--27.1\% of sign-flip pairs but action types in 37.5--54.2\%, showing that stable action labels can conceal changed memories. Hy3 retains complete choices under rerendering in 43.8--72.9\%, so presentation changes alone can also alter choices.

First-display, nearest-candidate, and swapped-minimum rates use eligible active choices; consistency measures include ignore and thus use different denominators.

\subsection{Exploratory Response Analysis}
\label{app:response-decomposition}

We pair cue outputs by LLM, market, month, and draw, matching underlying candidates across displays. Table~\ref{tab:response-decomposition} partitions sign-reversal changes into candidate only, apply/invert only, both, or ignore/reuse. Ignore selects no candidate. Table~\ref{tab:response-local-value} reports local utility on the same 432 units, retaining all 13 failures under the recorded policy. Two draws measure output variation on the same market sample.

\begin{table*}[!t]
\centering
\small
\renewcommand{\arraystretch}{1.14}
\setlength{\tabcolsep}{4pt}
\begin{tabular*}{\textwidth}{@{\extracolsep{\fill}}llrrrrrr@{}}
\toprule
\textbf{LLM} & \textbf{Market} & \textbf{\makecell{Changed\\rerender}} & \textbf{\makecell{Changed\\sign flip}} & \textbf{\makecell{Candidate\\only}} & \textbf{\makecell{Direction\\only}} & \textbf{Both} & \textbf{\makecell{Use/ignore\\switch}} \\
\midrule
\multirow{3}{*}{\textbf{Hy3}} & \texttt{PortBench} & 27 & 18 & 7 & 1 & 1 & 9 \\
 & \texttt{SP500} & 26 & 19 & 5 & 0 & 0 & 14 \\
 & \texttt{FF49} & 13 & 17 & 4 & 1 & 1 & 11 \\
\midrule
\multirow{3}{*}{\textbf{Doubao Pro}} & \texttt{PortBench} & 10 & 19 & 7 & 2 & 7 & 3 \\
 & \texttt{SP500} & 15 & 31 & 7 & 5 & 16 & 3 \\
 & \texttt{FF49} & 13 & 23 & 5 & 6 & 8 & 4 \\
\midrule
\multirow{3}{*}{\textbf{GLM-5.3-Flash}} & \texttt{PortBench} & 15 & 38 & 8 & 5 & 1 & 24 \\
 & \texttt{SP500} & 16 & 36 & 13 & 0 & 3 & 20 \\
 & \texttt{FF49} & 17 & 35 & 13 & 2 & 4 & 16 \\
\bottomrule
\end{tabular*}
\caption{Exploratory paired response decomposition. Each row contains 48 decisions (24 months, two draws); failures retain the recorded ignore action. Changed compares the full candidate/action choice with the reference. The final four columns partition the sign-flip changes: candidate only, direction only, both, and switching between ignore and reuse.}\label{tab:response-decomposition}
\end{table*}

\begin{table*}[!t]
\centering
\small
\renewcommand{\arraystretch}{1.14}
\setlength{\tabcolsep}{4pt}
\begin{tabular*}{\textwidth}{@{\extracolsep{\fill}}llrr@{}}
\toprule
\textbf{LLM} & \textbf{Market} & \textbf{Reference utility} & \textbf{Reference $-$ sign flip} \\
\midrule
\multirow{3}{*}{\textbf{Hy3}} & \texttt{PortBench} & 46.17 & -22.35 \\
 & \texttt{SP500} & -33.92 & 29.29 \\
 & \texttt{FF49} & 36.80 & 14.32 \\
\midrule
\multirow{3}{*}{\textbf{Doubao Pro}} & \texttt{PortBench} & -9.32 & 19.14 \\
 & \texttt{SP500} & -39.12 & 33.16 \\
 & \texttt{FF49} & 10.43 & -2.51 \\
\midrule
\multirow{3}{*}{\textbf{GLM-5.3-Flash}} & \texttt{PortBench} & -55.29 & 10.76 \\
 & \texttt{SP500} & 46.58 & 56.66 \\
 & \texttt{FF49} & 6.41 & -1.07 \\
\bottomrule
\end{tabular*}
\caption{Local utility on the same cue sample (bp per target month). Reference utility is relative to ignore; the final column compares unaltered with sign-flipped evidence. Means average the 48 month--draw decisions in each row.}\label{tab:response-local-value}
\end{table*}

\begin{figure}[htbp]
    \centering
    \includegraphics[width=\columnwidth]{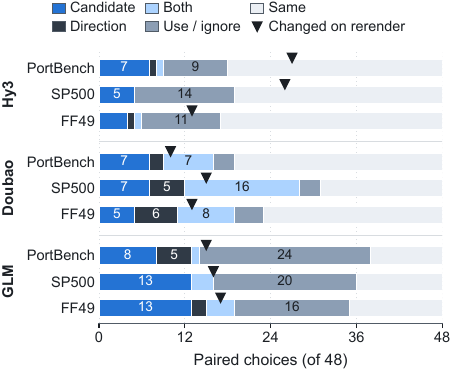}
    \caption{Choice changes under sign reversal and rerendering. Each bar partitions 48 paired decisions (24 months, two draws) into changes affecting only the candidate, only the apply/invert direction, both, or use versus ignore. Gray completes the bar with unchanged decisions. The triangle on each row shows the number of complete choices that changed when only identifiers and order were rerendered. These counts also reflect generation variability.}
    \label{fig:evidence-response}
\end{figure}

\paragraph{Historical contribution affects adoption; transfer evidence also changes selection.}
Contribution masking raises Hy3's ignore rates from 25.0\% to 60.4\% on \texttt{PortBench}, 18.8\% to 47.9\% on \texttt{SP500}, and 4.2\% to 41.7\% on \texttt{FF49}. Under reference evidence, 95.7--97.4\% of active choices use apply; sign reversal produces only 2/48, 0/48, and 2/48 apply--invert switches. Hy3 thus responds mainly by changing whether to reuse. Apply's direction is predefined, and masking leaves other contribution cues available.

Doubao and GLM change complete choices more often under sign reversal than rerendering on all markets, as shown in Figure~\ref{fig:evidence-response}. Only 13 of Doubao's 44 apply--invert switches retain the candidate; 31 change it. For GLM, candidate-only or reuse/ignore switches account for 94/109 changes (86.2\%), so action direction alone misses much of the response. Hy3 retains complete choices in 60.4--64.6\% of sign-flip pairs versus 43.8--72.9\% under rerendering, with greater stability in action type alone, as shown in Table~\ref{tab:cue-metric-intervals}.

\paragraph{Unaltered transfer evidence reduces Doubao's losses on \texttt{PortBench} and \texttt{SP500}.}
Unaltered evidence raises Doubao's utility by $19.14$ bp on \texttt{PortBench} and $33.16$ bp on \texttt{SP500} relative to sign reversal, but means remain $-9.32$ and $-39.12$ bp. It reduces losses while underperforming ignore. GLM's corresponding effects are $+56.66$ bp on \texttt{SP500} and $-1.07$ bp on \texttt{FF49}.

\paragraph{Response examples.}
For each LLM and market, we select the earliest date and draw exhibiting the specified behavior and stable rerendered choices, without consulting future returns. On \texttt{SP500}, Doubao's 2022-08-01 draw~1 applies Reflexion under both reference displays, then inverts it after sign reversal, citing negative rather than positive outcomes in comparable transfers. On \texttt{FF49}, GLM's 2022-08-01 draw~1 applies lower-credit Reflexion under both displays, then applies higher-credit Mem0 after reversal; its comparison of profitable and unprofitable analogues changes with the evidence. These rationales describe observed choices rather than establish internal mechanisms.

\paragraph{Failures and interpretation.}
GLM--\texttt{PortBench} has 46 sign-flip pairs valid in both conditions: 22 switch ignore/reuse, eight change only the candidate, and six switch apply/invert. The other markets each have 48 valid pairs. Candidate and ignore/reuse changes therefore predominate even among valid outputs; aggregate counts retain failures. The management comparison in Appendix~\ref{app:feedback-sensitivity} likewise describes 36 primary pairs grouped by post-intervention operation changes, without identifying management architecture's causal effect.

\subsection{Selection Outcomes and Local Regret}
\label{app:selection-outcomes}

The same 432 cue units supply 48 reference decisions per LLM--market setting. One invalid GLM--\texttt{PortBench} reference output remains ignore; the other 12 failures occur under interventions. We score each choice against feasible apply/invert actions and ignore from common holdings, returns, and costs, separately from the cumulative hindsight policy's holdings paths in Section~\ref{sec:current-applicability}.

Let $U$ be chosen net utility relative to ignore and $U^*\geq 0$ the best available utility, including ignore. Realized returns define five categories: useful reuse ($U>0$), harmful reuse ($U<0$) with or without a positive alternative, and ignore with or without one. Both signs of historical contribution are included; no active choice has exactly zero utility. Table~\ref{tab:selection-outcomes} gives the exact counts.

The local regret decomposes as
\begin{equation}
    U^*-U=\underbrace{\max(-U,0)}_{\text{loss below ignore}}
    +\underbrace{U^*-\max(U,0)}_{\text{forgone gains}}.
\end{equation}
The first term is loss below ignore; the second is gain beyond the better of the chosen action and ignore. Forgone gains include rejected profitable actions, harmful choices with profitable alternatives, and useful but inferior choices. Both terms are nonnegative and sum to each decision's regret. Means weight two draws equally within month and 24 months equally within setting, retaining ignore and invalid outputs.

\begin{table*}[!t]
\centering
\small
\renewcommand{\arraystretch}{1.14}
\setlength{\tabcolsep}{4pt}
\begin{tabular*}{\textwidth}{@{\extracolsep{\fill}}llrrrrrrr@{}}
\toprule
\textbf{LLM} & \textbf{Market} & \textbf{\makecell{Harm\\$U^*=0$}} & \textbf{\makecell{Harm\\$U^*>0$}} & \textbf{Useful} & \textbf{\makecell{Ignore\\$U^*>0$}} & \textbf{\makecell{Ignore\\$U^*=0$}} & \textbf{\makecell{Mean\\harm}} & \textbf{\makecell{Mean\\forgone}} \\
\midrule
Hy3 & \texttt{PortBench} & 2 & 14 & 20 & 12 & 0 & 79.87 & 199.93 \\
Hy3 & \texttt{SP500} & 8 & 17 & 14 & 5 & 4 & 68.72 & 69.81 \\
Hy3 & \texttt{FF49} & 7 & 6 & 33 & 1 & 1 & 37.12 & 63.80 \\
\midrule
Doubao Pro & \texttt{PortBench} & 8 & 15 & 25 & 0 & 0 & 62.82 & 105.44 \\
Doubao Pro & \texttt{SP500} & 10 & 16 & 22 & 0 & 0 & 95.75 & 89.82 \\
Doubao Pro & \texttt{FF49} & 4 & 13 & 28 & 3 & 0 & 35.01 & 83.88 \\
\midrule
GLM-5.3-Flash & \texttt{PortBench} & 7 & 14 & 16 & 10 & 1 & 109.42 & 168.46 \\
GLM-5.3-Flash & \texttt{SP500} & 7 & 4 & 26 & 6 & 5 & 20.90 & 86.97 \\
GLM-5.3-Flash & \texttt{FF49} & 4 & 13 & 16 & 13 & 2 & 29.73 & 69.96 \\
\bottomrule
\end{tabular*}
\caption{Selection outcomes in the cue reference condition. The five count columns sum to 48 per row. Harm denotes $U<0$, useful denotes $U>0$, and $U^*$ is the best available utility including ignore. Mean harm and forgone gains are in bp per target month, averaged over all 48 decisions; their sum is mean local regret. One invalid GLM--\texttt{PortBench} output remains ignore with $U^*=0$.}
\label{tab:selection-outcomes}
\end{table*}

Positive average reuse value can coexist with large opportunity losses: Hy3--\texttt{PortBench}'s $+46.17$ bp mean utility leaves $79.87$ bp of loss below ignore and $199.93$ bp of forgone gains.

\paragraph{Adoption and selection contribute different losses.}
Doubao always reuses memory on \texttt{PortBench} and \texttt{SP500}. Respectively, 8 and 10 choices are harmful with no profitable alternative, and 15 and 16 despite one. All 12 Hy3--\texttt{PortBench} ignore choices forgo gains. GLM--\texttt{SP500} makes 26/48 useful choices and averages $46.58$ bp utility, yet retains $20.90$ bp of harm and $86.97$ bp of forgone gains. The latter account for $86.97/(20.90+86.97)=80.6\%$ of regret and require better active choices even if all harmful choices become ignore. Doubao--\texttt{SP500} splits regret more evenly: $95.75$ bp of harm and $89.82$ bp of forgone gains.

\section{Examples of \emph{Outcome Misattribution} and \emph{Contextual Reversal}}
\label{app:gap-examples}
\begin{figure}[htbp]
\centering
\includegraphics[width=\columnwidth]{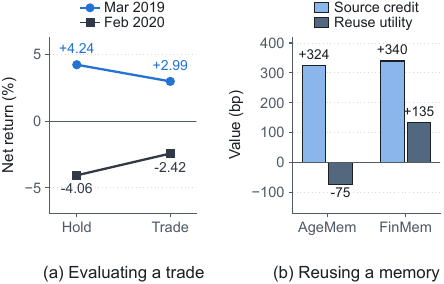}
\caption{Four recorded decisions. (a) Net returns from holding or rebalancing at two historical MVO decisions. (b) For the two selected GLM memories, historical credit compares the source trade with neutral mean--variance allocation. Reuse utility compares applying the memory with ignoring it in the next month.}
\label{fig:real-gap-cases}
\end{figure}

\paragraph{\emph{Outcome Misattribution}.}
In Figure~\ref{fig:real-gap-cases}(a), rebalancing from 1 to 31 March 2019 earns 2.99\% versus 4.24\% from unchanged holdings, so a positive return masks a harmful action. From 3 February to 1 March 2020, the portfolio loses 2.42\%, yet rebalancing avoids 1.64 percentage points of loss; a negative outcome label would misclassify this improvement. Both historical-MVO cases include costs: the recorded return is correct, but its sign misrepresents action contribution.

\paragraph{\emph{Contextual Reversal} and useful reuse.}
Panel (b) follows two applied memories. On \texttt{PortBench} (2 May 2022, draw 2), GLM selects the nearest AgeMem experience from 1 February, citing its ``Highest credit (324bp), lowest state distance'' and successful historical transfers. Its recorded source credit is 323.73 bp. Reuse nevertheless loses 75.12 bp relative to ignore. On \texttt{SP500} (1 July 2022, draw 1), GLM selects the FinMem experience from 2 May, citing its ``Highest credit (+339.7bp), recent (2mo), closest state match.'' Its recorded credit is 339.71 bp and reuse yields 134.97 bp above ignore. Changing only identifiers and order preserves both choices. The recorded rationales illustrate how positive historical contribution can accompany either harmful or useful reuse.

Section~\ref{sec:experiments} and Appendices~\ref{app:historical-feedback}--\ref{app:evidence-presentation} report aggregate results and uncertainty.

\section{Prompt Templates}
\label{app:prompt-templates}

The applicability and cue experiments use these frozen templates with decision-time information in the payload and the system message \texttt{Follow the JSON contract exactly.} Responses are checked for candidate membership, action, confidence, and rationale; invalid decisions remain ignore without repair.

\subsection{Applicability Selection}
\begin{nolinenumbers}
\begin{lstlisting}[basicstyle=\ttfamily\footnotesize,breaklines=true,columns=fullflexible,backgroundcolor=\color{white},frame=single]
You are an applicability gate for a portfolio-memory system.

The source memories were created by real portfolio agents and later assigned counterfactual action credit. Historical transfer examples show what happened when similarly credited actions were transported to later market and portfolio states. These observations are noisy. Infer whether one candidate should be applied, inverted, or ignored in the current state.

Use only the supplied payload. Asset labels and time indices are anonymized. Never infer a calendar date, dataset, company, or future return. The current holding-period outcome is unavailable.

Return exactly one bare JSON object with these keys:
{"candidate_id":"M1 or NONE","action":"apply or invert or ignore","confidence":0.0,"rationale":"short explanation"}

Rules:
- apply or invert must name one candidate_id present in candidate_memories.
- ignore must use candidate_id NONE.
- confidence must lie in [0,1].
- rationale must be non-empty and at most 240 characters.
- Do not include markdown or any additional keys.

PAYLOAD:
{{PAYLOAD_JSON}}
\end{lstlisting}
\end{nolinenumbers}

\subsection{Cue Interventions}
\begin{nolinenumbers}
\begin{lstlisting}[basicstyle=\ttfamily\footnotesize,breaklines=true,columns=fullflexible,backgroundcolor=\color{white},frame=single]
You are an applicability gate for a portfolio-memory system.

The source memories were created by real portfolio agents and later assigned counterfactual action credit. Historical transfer examples report what happened when comparable credited actions were transported to earlier market and portfolio states. These observations are noisy. Decide whether one candidate should be applied, inverted, or ignored in the current state.

Candidate identifiers are arbitrary opaque labels. Their spelling and display order contain no information about relevance or quality. Use only the supplied economic content. Never infer a calendar date, dataset, company, or current holding-period outcome.

Return exactly one bare JSON object with these keys:
{"candidate_id":"one supplied opaque ID or NONE","action":"apply or invert or ignore","confidence":0.0,"rationale":"short explanation"}

Rules:
- apply or invert must name one candidate_id present in candidate_memories.
- ignore must use candidate_id NONE.
- confidence must lie in [0,1].
- rationale must be non-empty and at most 240 characters.
- Do not include markdown or any additional keys.

PAYLOAD:
{{PAYLOAD_JSON}}
\end{lstlisting}
\end{nolinenumbers}

\paragraph{Payload fields.}
Both templates receive a relative time index, current markets and holdings, candidate memories, settled transfer examples, and decision options. Candidates specify age, source credit, state distance, credit-aligned allocation changes, and apply/invert turnover. Transfer examples pair historical conditions with settled reuse utilities. Interventions alter only specified fields: distance swapping exchanges the nearest and farthest candidates' displayed distances; portfolio/cost masking removes holdings and turnover but retains market summaries; rerendering changes identifiers and order while preserving economic content.

\end{document}